\documentclass{article}

\usepackage{xcolor}
\usepackage{algorithm}
\usepackage{algpseudocode}
\usepackage[utf8]{inputenc} 
\usepackage[T1]{fontenc}    
\usepackage{hyperref}       
\usepackage{url}            
\usepackage{booktabs}       
\usepackage{amsfonts}       
\usepackage{nicefrac}       
\usepackage{microtype}      
\usepackage{graphicx}
\usepackage{natbib}
\usepackage{doi}
\usepackage{amsmath}

\usepackage[preprint]{neurips_2026}

\title{OcMAE: Ocean Masked Autoencoders for Biogeochemistry Prediction}

\author{
  Zuchuan Li \\
  Duke Kunshan University\\
  Jiangsu, China \\
  \texttt{zuchuan.li@dukekunshan.edu.cn} \\
  \And
  Kaishan Song \\
  Northeast Institute of Geography and Agroecology \\
  Jilin, China \\
  \texttt{songks@neigae.ac.cn} \\
  \And
  Changyou Chen \\
  State University of New York at Buffalo \\
  New York, USA \\
  \texttt{changyou@buffalo.edu} \\
  \And
  Yibin Huang \\
  Xiamen University \\
  Fujian, China \\
  \texttt{yibin.huang@xmu.edu.cn} \\
  \And
  Weiyi Tang \\
  University of South Florida \\
  Florida, USA \\
  \texttt{weiyitang@usf.edu} \\
  \And
  Weilei Wang \\
  Xiamen University \\
  Fujian, China \\
  \texttt{weilei.wang@xmu.edu.cn} \\
}

\begin{document}

\maketitle

\begin{abstract}
Learning from sparse labeled data remains a central challenge in machine learning. While large-scale pretraining has driven major advances in domains such as computer vision and natural language processing, its potential for scientific data remains largely unexplored. We introduce Ocean Masked Autoencoders (OcMAE), a self-supervised framework that learns representations from large-scale satellite observations spanning 2003–2023 to improve downstream prediction tasks in ocean biogeochemistry. OcMAE incorporates two key components. First, it discretizes continuous satellite observations into bins, facilitating representation learning while naturally accommodating missing values. Second, it leverages large-scale satellite observations for self-supervised pretraining, enabling the model to learn informative representations of underlying biogeochemical processes. We establish a connection between masked reconstruction and the tracer transport equation, providing a physical interpretation of the learned representations and their relevance to ocean biogeochemical processes. We evaluate OcMAE on nine downstream tasks spanning different levels of data availability and complexity. OcMAE outperforms strong baselines, including random forests (RF), extreme gradient boosting (XGB), and tabular prior-data fitted networks (TabPFN), on three tasks: surface ocean $p$CO$_2$, air-sea O$_2$ flux, and net community production (NCP). The largest improvement is observed for NCP, where OcMAE achieves a coefficient of determination ($R^2$) of $0.297 \pm 0.022$, compared with $0.252 \pm 0.019$ for RF. However, RF and XGB remain competitive and achieve better performance on certain downstream tasks, such as net primary production (NPP). These results demonstrate that large-scale self-supervised pretraining on satellite observations can improve predictive performance on selected ocean biogeochemistry tasks. We hope this work provides a useful baseline and stimulates further research into improving global ocean biogeochemical predictions through transferable representations learned from abundant unlabeled scientific data.
\end{abstract}

\section{Introduction}
Deep neural networks (DNNs) have achieved strong performance across many domains, including natural language processing \citep{Devlin2019,Brown2020}, computer vision \citep{He2016,Dosovitskiy2021}, numerical weather forecasting \citep{Ravuri2021,Bi2023,Kochkov2024}, and computational biology \citep{Jumper2021}. Despite these successes, DNNs still struggle in many other domains. In particular, DNNs are often inferior to tree-based models on tabular data \citep{Gorishniy2021,Shwartz-Ziv2022}. This inferiority has been attributed to ensemble learning employed by tree-based models and to the characteristics of tabular data, including limited labeled data, missing values, noise, and heterogeneous variables with high nonlinearity.

Missing values are pervasive in scientific observations. For example, satellite observations often contain gaps due to cloud cover. While tree-based models can naturally accommodate missing values, DNNs typically rely on imputation, which may introduce bias and thereby degrade the quality of learned representations. Moreover, tree-based models efficiently capture highly nonlinear relationships by iterative binary partitioning which is relatively robust to noise in datasets. Inspired by this mechanism, recent studies have shown that feature discretization can also improve the performance of DNNs on tabular data \citep{Muller2022,Lee2024}.

Directly training DNNs with limited labeled data often leads to poor generalization. Representation learning via large-scale pretraining has emerged as an effective approach to address this challenge. For example, pretraining has achieved remarkable success in natural language processing \citep{Devlin2019,Brown2020} and computer vision \citep{Dosovitskiy2021,Bao2021,He2022,Feichtenhofer2022}, and has recently been explored for tabular datasets \citep{Gorishniy2021,Huang2020,Somepalli2021,Jaegle2021,Muller2022,Hollmann2025}. In particular, masked autoencoders (MAE), a self-supervised learning (SSL) framework originally developed for images, have recently been applied to satellite observations \citep{Cong2022,Hong2024,Tarasiou2023,Szwarcman2025,Dawson2025}. These approaches assume that models learn representations (latent) that capture data structures (distributions) from large amounts of unlabeled data \citep{Vincent2008,Vincent2010}. The representations are informative and transferable to downstream tasks through fine-tuning on limited labeled data. However, it remains unclear why reconstructing masked inputs leads to representations that generalize well to downstream tasks, especially for scientific datasets with strong physical constraints and structured dependencies.

\begin{figure}[h!]
  \centering
    \includegraphics[width=0.95\textwidth]{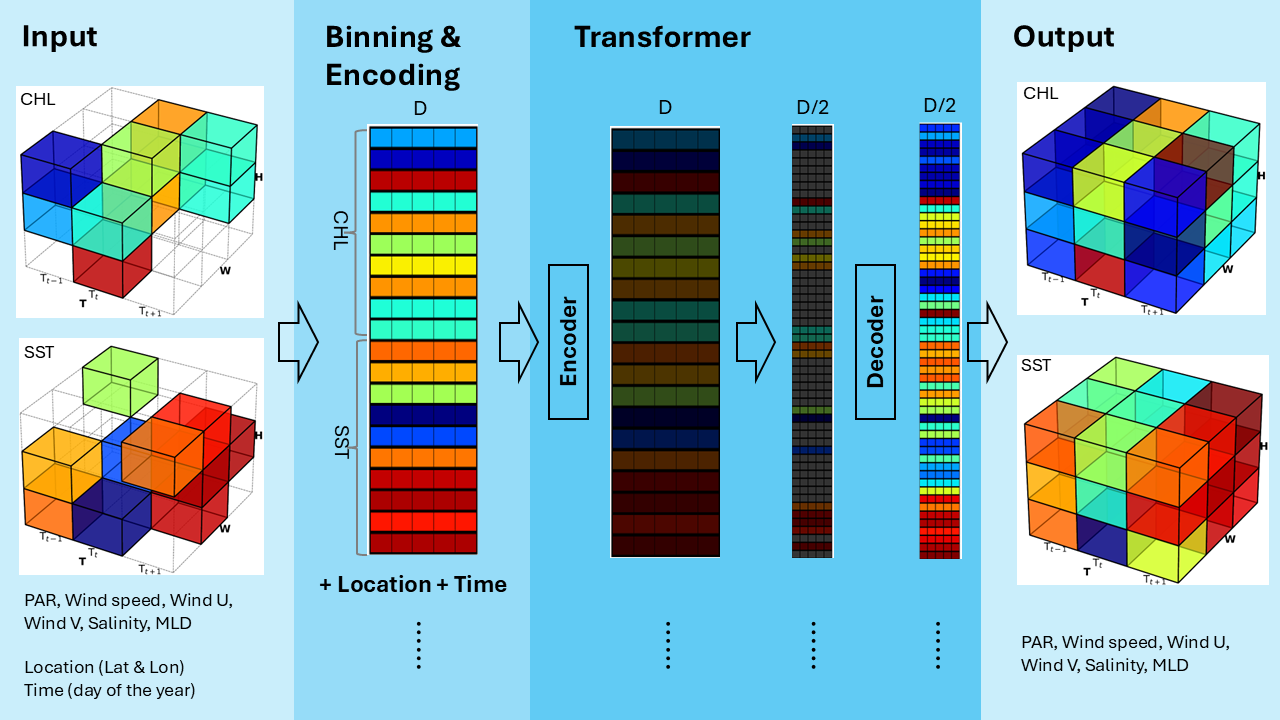}
    \caption{Our proposed framework for learning the robust representations of oceanic biogeochemical processes from large-scale satellite observations. The input variables are discretized to enhance representation capacity and to accommodate missing values. By reconstructing randomly masked values from visible ones, the model is enabled to learn physical processes (e.g., advection and diffusion) and biological dynamics such as the sensitivity of source-sink term to temporal variations in environmental factors.}
  \label{figure_flowchart}
\end{figure}

In this work, we introduce Ocean Masked Autoencoders (OcMAE; Figure \ref{figure_flowchart}), a SSL framework designed for oceanic datasets with missing observations and highly nonlinear relationships between inputs and outputs. Our approach integrates quantile-binning-based feature tokenization with MAE pretrained on large-scale satellite observations. We evaluate OcMAE on nine prediction tasks spanning carbon, oxygen, and nitrogen cycles: surface seawater carbon dioxide (CO$_2$) partial pressure (\(p\)CO$_2$), surface ocean oxygen (O$_{2}$) concentration, air-sea O$_{2}$ flux, net community production (NCP), net primary production (NPP), gross primary production (GPP), community respiration (CR), nitrogen (N$_2$) fixation, and nitrification. We benchmark OcMAE against strong baselines, including random forests (RF) \citep{Breiman2001}, extreme gradient boosting (XGB) \citep{Chen2016}, and tabular prior-data fitted networks (TabPFN) \citep{Hollmann2025}.

Our main contributions lie at the intersection of machine learning and ocean science:
\begin{itemize}
    \item \textbf{Large-scale pretraining on satellite ocean observations:} We introduce a discretization-based representation that converts continuous satellite observations into discrete tokens, enabling masked autoencoder pretraining on large-scale satellite datasets while naturally accommodating missing observations.
    \item \textbf{Physical interpretation of masked autoencoders:} We derive a connection between masked reconstruction and the tracer transport equation, providing a physical interpretation of the learned representations and their relevance to ocean biogeochemical processes.
    \item \textbf{Improved predictive performance on ocean biogeochemical tasks:} We evaluate OcMAE across nine downstream prediction tasks and demonstrate superior performance over strong baselines on three tasks: surface-ocean $p$CO$_2$, air-sea O$_2$ flux, and NCP.
\end{itemize}

\section{Related Works} 
\textbf{Machine Learning for Oceanic Biogeochemistry}. Machine learning algorithms have been widely adopted to scale up key marine biogeochemical variables, including N$_2$ fixation rate \citep{Tang2019}, NCP \citep{Li2016}, GPP \citep{Huang2021}, O$_2$ concentration \citep{Lu2024,Giglio2018,Ito2024,Sharp2023}, and air-sea CO$_2$ flux \citep{Gloege2022,Landschutzer2015}. The performance of these approaches depends on the availability of training data. However, observations are typically sparse and unevenly distributed across the ocean. In addition, separate models are often developed for individual variables despite their shared underlying biogeochemical processes. In contrast, we develop a model pretrained on large-scale satellite observations, capturing shared representations of biogeochemical dynamics in the world's oceans.

\textbf{DNNs for Tabular Data}. Our model is related to attention-based architectures for tabular data. TabTransformer improves representations for categorical variables by encoding them with transformer layers \citep{Huang2020}. Subsequent work extends this approach to continuous variables \citep{Gorishniy2021}. To better capture input-output relationships, recent methods discretize continuous variables and encode both discretized and categorical features before applying transformer layers \citep{Lee2024}. Quantile binning is also employed by XGB to efficiently approximate optimal split points for continuous variables \citep{Chen2016}. While our framework shares similarities with these approaches \citep{Chen2016,Lee2024}, we aim to learn representations that generalize across the global ocean through large-scale pretraining on satellite observations.

\textbf{Physics-Informed DNNs}. Imposing structures on machine learning frameworks often improves their learnability and generalization. One such structures is differential equations that describe physical processes (e.g., Navier-Stokes equations). For example, previous studies have shown that integrating parts of differential equations into diffusion models can improve model performance \citep{Xu2025}. DNNs can also be used to solve differential equations, or systems of differential equations, by incorporating them into the loss function \citep{Raissi2019,Lu2021}. Existing studies have further demonstrated the promise of integrating DNNs with state estimation (i.e., data assimilation in geoscience) \citep{Reichstein2019,Cheng2023}. In contrast to these approaches, we aim to learn implicit physical structures from massive unlabeled data, capturing the underlying data-generating processes and improving downstream task performance.

\textbf{Unsupervised Pretraining}. Our approach aligns with a line of research that learns robust data representations through large-scale pretraining \citep{Devlin2019,Brown2020}. Pretrained models are then adapted to various downstream applications via fine-tuning on labeled data, enhancing model performance \citep{Erhan2010,Larochelle2011,Germain2015}. Representation learning in self-supervised learning frameworks is commonly achieved by designing loss functions (e.g., contrastive losses) \citep{Hadsell2006,He2020} or by constructing pretext tasks (e.g., denoising autoencoders) \citep{Vincent2008}. Our approach belongs to the latter category. 

Our approach builds on the MAE, a SSL algorithm inspired by masked language modeling (MLM) \citep{He2022}. MAE has been extended to learn spatiotemporal representations of videos \citep{Feichtenhofer2022}, satellite data \citep{Cong2022,Szwarcman2025,Hong2024}, and ocean color \citep{Dawson2025}. Our work is related to BEIT \citep{Bao2021}, which reconstructs tokenized image patches to capture long-range dependencies while discarding fine-grained details. Similar ideas of reconstructing simplified data (i.e., latent variables learned from variational autoencoders \citep{Kingma2014}) have been explored in earlier studies \citep{Ramesh2021,Chen2020}. Our work is particularly related to \citet{Szwarcman2025,Dawson2025}, which adapt pretrained MAE models to predict terrestrial GPP, chlorophyll (Chl), and NPP. In contrast to \citet{Dawson2025}, our model learns representations of spatiotemporal processes by reconstructing tiers of discretized data on pixel level. We derive a connection between masked reconstruction and the tracer transport equation, providing a physical interpretation of the learned representations and their relevance to ocean biogeochemical processes.

\section{Background}
\subsection{Transformers}
The architecture of transformers consists of an encoder-decoder structure, with both components composed of stacked layers built upon multiheaded self-attention (MSA)~\citep{Radford2019}: 
\begin{equation}
    n^l=LN(h^l),
\end{equation}
\begin{equation}
    a^l=MSA(n^l)+h^l,
\end{equation}
\begin{equation}
    h^{l+1}=MLP(a^l)+a^l,
\end{equation}
where \(l\) is the index of stacked layers, \(MLP\) represents multi-layer perception, and \(LN\) denotes layer normalization \citep{Ba2016}. More details on transformers can be found in \cite{Vaswani2017}.

\subsection{Masked Autoencoders}
MAE is a variant of the MLM framework, a SSL approach rooted in denoising autoencoders \citep{He2022,Vincent2008,Vincent2010}. Denoising autoencoders are mathematically equivalent to score matching, which learns the gradient of the log-density with respect to data \citep{Hyvarinen2005,Vincent2008,Vincent2011,SohlDickstein2015,Ho2020,Song2021}:
\begin{equation}
\label{equation-denoising}
    \min \limits_{\theta} \mathbb{E}_{q_{\sigma}(\mathbf{x}, \mathbf{\hat{x}})} \left[ \frac{1}{2} \big\| \psi({\hat{\mathbf{x}}};\theta) - \nabla_{\mathbf{\hat{x}}} \log q_{\sigma}(\mathbf{\hat{x}} \mid \mathbf{x}) \big\|^2_2 \right],
\end{equation}
where \(\mathbf{x}\) denotes the original data, \(\mathbf{\hat{x}}\) is the corrupted data, \(\psi(.;\theta)\) is a parametric model, and \(q_{\sigma}(\mathbf{\hat{x}}|\mathbf{x})\) defines the noising process. In MAE, \(q_{\sigma}(\mathbf{\hat{x}}|\mathbf{x})\) corresponds to randomly masking a subset of input values, which are subsequently reconstructed from unmasked (visible) values:
\begin{equation}
\label{equation-mae}
    \min \limits_{\theta} \mathbb{E}_{q_{\sigma}(\mathbf{x}, \mathbf{M} \circ \mathbf{x})} \left[ -\log p_{\theta} (\mathbf{M} \circ \mathbf{x} \mid \mathbf{(1-M)} \circ \mathbf{x}) \right],
\end{equation}
where \(\mathbf{M}\) represents masking vector and \(\circ\) denotes element-wise multiplication. Therefore, MAE is closely linked to the pseudolikelihood estimation~\citep{Besag1975}.

\section{Ocean Masked Autoencoders}

\subsection{Feature Discretization}
Consider a data set \(\{\mathbf{x}_1,\mathbf{x}_2,...,\mathbf{x}_n\}\), where each observation \(\mathbf{x}_i=(x_{i,1},x_{i,2},...,x_{i,p})\) represents a vector with \(p\) entries (i.e., \(\mathbf{x}_i\in \mathbb{R}^p\)). Feature discretization partitions the range of a continuous variable (e.g., \(x(.,j)\)) into \(T\) non-overlapped tiers as follows:
\begin{equation}
    B_{t,j}=[b_{t,j},b_{t+1,j}), \, t=0,...,T-1,
\end{equation}
where \(t\) is the index of tiers, and \(b_{t,j}\) and \(b_{t+1,j}\) denote the lower and upper boundaries, respectively. Collectively, the set of tiers \(B_j=\{B_{0,j},B_{1,j},...,B_{T-1,j} \}\) covers the range of \(x_{.,j}\). A new observational value \(x_{i,j}\) is assigned to the tier \(B_{t,j}\) if \(b_{t,j}\leq x_{i,j}<b_{t+1,j}\).

One challenge in feature discretization is the selection of tier boundaries. Quantile binning approach partitions a continuous feature into \(T\) tiers of equal size:
\begin{equation}
    \frac{1}{T}=\frac{1}{n}\sum_{k=1}^{n}\mathbf{1}(x_{k,j}\in B_{t,j}), \, \forall t \in \{0,...,T-1\},
\end{equation}
where \(\mathbf 1(.)\) is the indicator function. Missing values are assigned to a new tier \(B_{T,j}\). A discretized representation with sufficiently many tiers can theoretically approximate a continuous variable to arbitrary precision. In practice, however, the optimal discretization is constrained by a trade-off between bias (coarse bins) and variance (fine bins), further influenced by observational noise and the effective sample size of the training dataset.

\subsection{Embedding}
Each tier of discretized features is represented as a $D$-dimensional embedding vector \(\mathbf{y}_{t,j}\in \mathbb{R}^D\), obtained from a learnable codebook. Because self-attention discards order information, the embedding vector is further encoded with order information through adding a bias term that is a combination of local (not learnable) and global (learnable) positional encodings. The local positional encoding follows the standard transformer-based approach to encode spatial (i.e., row and column of the pixel in the image cube), temporal (i.e., the order of consecutive 8-day averages), and spectral (i.e., variable) information. It is represented as $\mathbf{e}_{\mathrm{loc}} = [\mathbf{e}_l, \mathbf{e}_c] \in \mathbb{R}^D$, where $\mathbf{e}_{\mathrm{loc}}$ is a concatenation of spatial location $\mathbf{e}_l \in \mathbb{R}^{D/2}$ and a joint spectral-temporal encoding $\mathbf{e}_c \in \mathbb{R}^{D/2}$.

The global positional encoding captures seasonality and geographical location. Seasonality is represented as the day of year based on 8-day composites, treated as a categorical variable, and embedded via a learnable codebook: \(\mathbf{e}_s\in \{\mathbf{s}_1, \dots ,\mathbf{s}_{46}\}\), where \(\mathbf{s}_i\in \mathbb{R}^D\). Geographical location is encoded using latitude and longitude. Due to computational constraints, we do not learn a separate embedding for each location. Instead, we project them into a $D$-dimensional vector space: \(\mathbf{e}_g = f(\mathrm{latitude}, \mathrm{longitude})\), where \(\mathbf{e}_g\in \mathbb{R}^D\). Finally, the local positional encoding, seasonal embedding, and geographical embedding are added to \(\mathbf{y}_{t,j}\):
\begin{equation}
    \mathbf{z}_{t,j}=\mathbf{y}_{t,j}+\mathbf{e}_{\mathrm{loc}}+\mathbf{e}_s+\mathbf{e}_g.
\end{equation}

\subsection{Masked Reconstruction for Learning Spatiotemporal Dynamics}
Masking can be interpreted as introducing structured corruption to the data, while reconstruction corresponds to learning conditional distributions that approximate the joint data distribution \citep{Germain2015,Chen2020,vandenOord2016} or equivalently, score functions with respect to the data \citep{Vincent2008,Vincent2011,Hyvarinen2005}. This perspective is conceptually analogous to inferring oceanic biogeochemical processes governed by the tracer transport equation:
\begin{equation}
\label{equation-ad}
    \frac{\partial C}{\partial t}=-\nabla \cdot(UC)+\nabla \cdot(K\nabla C)+S,
\end{equation}
where \(C\) denotes tracer concentration, \(U\) denotes the velocity field, \(K\) is the diffusivity, \(S\) denotes the source-sink term, \(\partial C/ \partial t\) represents the local rate of change, \(\nabla \cdot(UC)\) denotes the advection, and \(\nabla \cdot(K\nabla C)\) denotes the diffusion. 

When trained on spatiotemporal fields, masked reconstruction encourages the model to learn statistical dependencies that reflect a combination of transport and biogeochemical processes. In this sense, pretraining can be viewed as implicitly capturing a discrete approximation to the dynamics governing tracer evolution and inducing a data-driven prior over spatiotemporal dynamics. For example, local variability in Chl can be expressed as:
\begin{equation}
\label{equation-ad-discrete-matrix}
\mathbf{A}^{n+1}\mathbf{C}^{n+1}
+\mathbf{A}^{n}\mathbf{C}^{n}
+\mathbf{B}_I^{n}\left(\mathbf{I}^{n}-\mathbf{I}^{n+1}\right)
+\mathbf{B}_T^{n}\left(\mathbf{T}^{n}-\mathbf{T}^{n+1}\right)
+\mathbf{B}_N^{n}\left(\mathbf{N}^{n}-\mathbf{N}^{n+1}\right)
+\mathbf{S}^{n}=0,
\end{equation}
where \(\mathbf{C}^{n}\), \(\mathbf{I}^{n}\), \(\mathbf{T}^{n}\), and \(\mathbf{N}^{n}\) denote spatiotemporal fields of tracer concentration and environmental drivers, and \(\mathbf{S}^{n}\) denotes source-sink term. \(\mathbf{A}^{n}\) and \(\mathbf{B}_{x}^{n}\), where \(x\in I,T,N\), parameterize physical and biological interactions across space and time and are learned implicitly by the model. 

In practice, strong correlations in spatiotemporal fields can hinder representation learning. Masking alleviates this issue by reducing redundancy and acting as an implicit feature selection mechanism. For example, MAE typically mask up to \(75\%\) of input pixels, which is also used in this study. Accordingly, masked reconstruction can implicitly learn discrete transport operators from large-scale satellite observations, without requiring explicit physical constraints or supervision. The derivation of Equation (\ref{equation-ad-discrete-matrix}) is provided in Appendix \ref{appendix-tracer-transport}.


\subsection{Objective Function}
We consider two reconstruction targets during pretraining: the original continuous values and discretized tiers. Because most biological parameters in our dataset follow log-normal distributions \citep{Campbell1995,Koch1966}, optimizing mean squared error (MSE) on continuous targets biases predictions toward high values. Therefore, we reconstruct discretized tiers following \cite{Lee2024}:
\begin{equation}
\label{equation-pretraining-loss}
    \mathcal{L}=\frac{1}{\sum \mathbf{M}_i} \sum_{\substack{i=1\\ \mathbf{M}_i=1}}^{p}\| g(x_{.,i})-f((\mathbf{1-M})\circ \mathbf{z};\theta)\|^2_2,
\end{equation}
where \(g\) represents a mapping from raw input values to reconstructed targets (e.g., tier index of masked value), \(f(.;\theta)\) is the model, and \(\mathbf{z}\) denotes the embedded representations of input data. We formulate the learning objective (Equation \ref{equation-pretraining-loss}) as regression to preserve the ordinal structure induced by discretization. Missing labels are excluded from the reconstruction loss (i.e., equation \ref{equation-pretraining-loss}) while their corresponding inputs remain visible to the model, as reconstructing unobserved labels does not have a clear physical interpretation in our data.

\section{Experiments}
\label{model-setup}
We evaluate several model variants described in Appendix \ref{appendix-model-variants}. Models are pretrained using large-scale 8-day satellite observations spanning 2003-2023 described in Appendix \ref{appendix-pretaining-data} and the loss function of Equation (\ref{equation-pretraining-loss}), and are fine-tuned on nine ocean biogeochemistry prediction tasks with different data availability and complexities, as described in Appendix \ref{appendix-downstream-task}. We benchmark the model against linear regression (LR), RF, XGB, multi-layer perceptron (MLP), and TabPFN, using the coefficient of determination (\(R^2\)) as the metric. Details of the training procedure, hyperparameters, and experimental setup are provided in Appendices \ref{appendix_experiment_details} and \ref{appendix_experiment_details_other_models}.

\section{Results}
\begin{table}[t]
  \caption{The prediction accuracies (\(R^2\)) of \(p\)CO$_2$, O$_2$ concentration, air-sea O$_2$ flux (O$_2$FLUX), NCP, and CR derived by different model variants. Model configuration is provided in Table~\ref{appendix-table-model-variants}. The uncertainties are quantified as one standard deviation (see Appendix \ref{appendix_experiment_details}).} 
  \label{tab-base}
  \begin{center}
    \begin{small}
      \begin{sc}
        \begin{tabular}{lccccccr}
          \toprule
          Model           &\(p\)CO$_2$        &O$_2$              &O$_2$flux          &NCP                &CR\\
          \midrule
          Base            &\(0.662\pm 0.009\) &\(0.971\pm 0.000\) &\(0.379\pm 0.004\) &\(0.258\pm 0.036\) &\(0.260\pm 0.026\)\\
          \hline
          BIN32           &\(0.637\pm 0.016\) &\(0.970\pm 0.000\) &\(0.335\pm 0.012\) &\(0.145\pm 0.036\) &\(0.244\pm 0.048\)\\
          BIN256          &\(0.655\pm 0.013\) &\(0.971\pm 0.001\) &\(0.371\pm 0.007\) &\(0.265\pm 0.024\) &\(0.297\pm 0.018\)\\
          BIN512          &\(0.668\pm 0.011\) &\(0.971\pm 0.001\) &\(0.366\pm 0.020\) &\(0.174\pm 0.050\) &\(0.290\pm 0.020\)\\
          BIN2048         &\(0.663\pm 0.013\) &\(0.971\pm 0.001\) &\(0.367\pm 0.014\) &\(0.189\pm 0.023\) &\(0.201\pm 0.029\)\\
          \hline
          L4              &\(0.640\pm 0.013\) &\(0.969\pm 0.002\) &\(0.353\pm 0.010\) &\(0.282\pm 0.023\) &\(0.289\pm 0.010\)\\
          L8              &\(0.641\pm 0.024\) &\(0.970\pm 0.001\) &\(0.369\pm 0.011\) &\(0.305\pm 0.018\) &\(0.218\pm 0.027\)\\
          L32             &\(0.669\pm 0.005\) &\(0.972\pm 0.000\) &\(0.387\pm 0.007\) &\(0.297\pm 0.022\) &\(0.198\pm 0.020\)\\
          \hline
          D32             &\(0.629\pm 0.018\) &\(0.970\pm 0.000\) &\(0.361\pm 0.006\) &\(0.293\pm 0.012\) &\(0.228\pm 0.020\)\\
          D128            &\(0.649\pm 0.019\) &\(0.971\pm 0.001\) &\(0.360\pm 0.011\) &\(0.258\pm 0.019\) &\(0.246\pm 0.009\)\\
          \hline
          S5              &\(0.622\pm 0.008\) &\(0.970\pm 0.001\) &\(0.351\pm 0.008\) &\(0.332\pm 0.008\) &\(0.238\pm 0.030\)\\
          S7              &\(0.617\pm 0.009\) &\(0.969\pm 0.001\) &\(0.348\pm 0.012\) &\(0.289\pm 0.040\) &\(0.258\pm 0.017\)\\
          \hline
          T2              &\(0.631\pm 0.017\) &\(0.970\pm 0.001\) &\(0.360\pm 0.023\) &\(0.128\pm 0.092\) &\(0.265\pm 0.026\)\\
          T5              &\(0.638\pm 0.023\) &\(0.970\pm 0.001\) &\(0.351\pm 0.010\) &\(0.212\pm 0.041\) &\(0.232\pm 0.029\)\\
          \hline
          PD$\_$few       &\(0.634\pm 0.017\) &\(0.962\pm 0.000\) &\(0.262\pm 0.007\) &\(0.310\pm 0.020\) &\(0.245\pm 0.026\)\\
          PD$\_$0.3       &\(0.643\pm 0.015\) &\(0.972\pm 0.000\) &\(0.372\pm 0.006\) &\(0.273\pm 0.010\) &\(0.244\pm 0.040\)\\
          PD$\_$Reg       &\(0.641\pm 0.010\) &\(0.970\pm 0.001\) &\(0.327\pm 0.012\) &\(0.245\pm 0.009\) &\(0.126\pm 0.008\)\\
          \hline
          NO$\_$Pre       &\(0.579\pm 0.026\) &\(0.961\pm 0.001\) &\(0.238\pm 0.014\) &\(-0.009\pm 0.020\)&\(0.092\pm 0.013\)\\
          NO$\_$Bin       &\(0.602\pm 0.011\) &\(0.970\pm 0.001\) &\(0.363\pm 0.008\) &\(0.202\pm 0.014\) &\(0.023\pm 0.012\)\\
          \bottomrule
        \end{tabular}
      \end{sc}
    \end{small}
  \end{center}
\end{table}

\subsection{Ablation Studies}
\label{session-alation-study}
Table~\ref{tab-base} summarizes the prediction accuracies of the model variants across the \(p\)CO$_2$, O$_2$, air-sea O$_2$ flux, NCP, and CR tasks. Overall, the models achieve higher accuracy for the inventory variables (O$_2$ and \(p\)CO$_2$) than for the rate variables (air-sea O$_2$ flux, NCP, and CR). The models perform best on the O$_2$ task and worst on the GPP, NPP, N$_2$ fixation, and nitrification tasks (Table~\ref{appendix-tab-pred-gpp-n2fix} in Appendix). These differences likely reflect variations in data availability (Table~\ref{tab-finning-data} in Appendix) and differences in the complexity of the input-output relationships.

\textbf{Model size}. Increasing the number of encoder layers from 4 to 32 (i.e., L4, L8, and L32) improves prediction accuracies for the \(p\)CO$_2$, O$_2$, air-sea O$_2$ flux, and NCP tasks, while providing no statistically significant improvement, or even slight degradation, for other tasks. Expanding the hidden dimension (i.e., D32 and D128) leads to moderate improvements for the \(p\)CO$_2$, O$_2$, and CR tasks, though these changes are not statistically significant. Overall, scaling model capacity does not uniformly improve performance, and optimal model size is task-dependent.

\textbf{Discretization}. Pretraining on large-scale satellite observations using discretized representations of continuous inputs improves predictive accuracy across downstream tasks compared with the model variant pretrained directly on continuous inputs (i.e., NO\_Bin). Model performance generally improves as the number of discretized bins increases, then plateaus or slightly declines. The initial gains likely reflect a finer representation of input variability. The subsequent saturation and degradation may arise from four factors. First, ocean color observations carry substantial uncertainties in low-value ranges due to imperfect atmospheric correction and limited sensor signal-to-noise ratios \citep{Hu2012}. Second, quantile-based binning with many bins produces very narrow intervals in low-value ranges due to log-normal distributions \citep{Campbell1995,Koch1966}. Third, input-output relationships in our tasks are inherently noisy, limiting the benefit of improved representation in variables. Fourth, larger bin vocabularies require more pretraining data to adequately learn embedding representations.

\textbf{Image size}. The prediction accuracy varies across tasks as the input image size increases. For example, the \(R^2\) for NCP increases to 0.332 when input image size is enlarged to \(5\times 5\), but it slightly decreases to 0.289 at \(7\times 7\). In contrast, enlarging the input image size degrades performance for most tasks, particularly \(p\)CO$_2$. We hypothesize that these differences may reflect mismatches in characteristic spatiotemporal scales between inputs and outputs across tasks. NCP varies on timescales of weeks, comparable to those of input variables such as Chl, and therefore benefits from additional local spatial context. By contrast, \(p\)CO$_2$ varies on longer timescales, thus incorporating larger spatial neighborhoods may introduce variability that acts as noise rather than signal.

\textbf{Input time series length}. Extending the input to three consecutive 8-day averages yields significant improvements for most tasks, but not for O$_2$ and N$_2$ fixation, suggesting importance of temporal variability in predicting most variables. Increasing the temporal window to five consecutive averages leads to plateaued or reduced performance, likely due to the inclusion of redundant information.


\textbf{Scaling pretraining data volume}. Pretraining on large-scale satellite observations improves predictive accuracy across downstream tasks compared with the model variant trained solely on labeled data without satellite pretraining (i.e., NO\_Pre). Prediction accuracies increase with  the spatial coverage and sampling rate of the pretraining data. However, they exhibit no statistically significant improvements when increasing the sampling rate from \(10\%\) to \(30\%\), except of O$_2$ and NCP, likely due to strong spatiotemporal correlations in satellite remote sensing observations.

\subsection{Benchmark Comparison}
Table~\ref{tab-benchmark} summarizes predictive performance (\(R^2\)) across \(p\)CO$_2$, O$_2$, air-sea O$_2$ flux, NCP, and CR estimated by LR, RF, XGB, MLP, TabPFN, and OcMAE (the model variant L32 is selected). All models achieve high prediction accuracy for the O$_2$ task. The superior performance arises from the robust relationship between temperature and O$_2$ solubility, which dominates surface ocean O$_2$ \citep{Garcia1992}. This relationship is relatively linear and stable across space and time, as evidenced in the high prediction accuracy of LR model (\(R^2=0.957\)). Also, sea surface temperature (SST) can be accurately derived from satellite observations \citep{Minnett2019}. OcMAE and TabPFN models achieve slightly higher prediction accuracy than the other models, likely because they can better capture biological O$_2$, which becomes important during the growing season \citep{Li2017,Li2018,Li2024}.

For the \(p\)CO$_2$ task, most models achieve \(R^2\in[0.5,0.7]\). Despite \(>2,000,000\) training data (Table~\ref{tab-finning-data} in Appendix), OcMAE still outperform the baselines, likely due to complex input-output relationship that varies across space and time. This is partly supported by the low predictive accuracy of LR (\(R^2=0.015\)), which can only capture linear dependencies between input and output variables.

For the air-sea O$_2$ flux task, most models achieve \(R^2\approx0.3\), with OcMAE consistently outperforming baselines with moderate gains. The low prediction accuracy for all models is partly attributable to uncertainties in the target data, which largely arise from estimating air-sea O$_2$ flux using gas exchange parameterizations \citep{Wanninkhof2009}.

For the NCP, CR, and NPP tasks, model performance diverges (Tables~\ref{tab-benchmark} and \ref{appendix-tab-pred-gpp-n2fix}). LR achieves \(R^2=0.170\) (NCP) and \(0.151\) (CR), while RF and XGB improve upon this by capturing nonlinear input-output relationships. MLP and TabPFN underperform relative to LR on NCP, suggesting overfitting under limited training data (Table~\ref{tab-finning-data} in Appendix). OcMAE achieves the best performance on NCP but underperforms RF, XGBoost, and TabPFN on NPP and CR. We hypothesize that this relatively weaker performance may be partly attributable to a temporal resolution mismatch between the satellite inputs and NPP measurements, which are obtained using incubation-based methods at a 24-hour temporal resolution. Representations learned from 8-day satellite inputs may not adequately capture the temporal variability relevant to daily NPP estimates, resulting in less informative features for this task. Additionally, the NPP task has only approximately 1,000 training samples (Table~\ref{tab-finning-data} in Appendix), which may be insufficient for effective fine-tuning of the pretrained model. The CR task has a few hundrud training samples (Table~\ref{tab-finning-data} in Appendix).


For the GPP, N$_2$ fixation, and nitrification tasks, all models perform poorly (Table~\ref{appendix-tab-pred-gpp-n2fix} in Appendix). This is likely due to limited training data, the complexities of the processes, and input features that are insufficient to capture spatiotemporal variability in these processes \citep{Tang2019}. These results highlight the challenges of predicting ocean biogeochemical variables from satellite observations and motivate future work.

Overall, OcMAE improves performance on three of nine downstream tasks, indicating that large-scale self-supervised pretraining on satellite observations enhances predictive accuracies and generalization in ocean biogeochemical prediction. Tree-based models (i.e., RF and XGB) remain strong baselines in some selected tasks. TabPFN performs well when input-output relationship is relatively simple (e.g., approximately linear), but it is prone to overfitting in complex tasks (e.g., NCP and CR).

\begin{table}[t]
  \caption{The prediction accuracy (\(R^2\)) of \(p\)CO$_2$, O$_2$ concentration, air-sea O$_2$ flux (O$_2$FLUX), NCP, and CR derived by linear regression (LR), random forests (RF), extreme gradient boosting (XGB), multi-layer perceptron (MLP), tabular prior-data fitted networks (TabPFN), and OcMAE (our) models. The uncertainties are quantified as one standard deviation (see Appendix \ref{appendix_experiment_details} for details).}
  \label{tab-benchmark}
  \begin{center}
    \begin{small}
      \begin{sc}
        \begin{tabular}{lccccccr}
          \toprule
          Model   &\(p\)CO$_2$        &O$_2$              &O$_2$flux          &NCP                &CR\\
          \midrule
          LR      &\(0.015\pm 0.002\) &\(0.957\pm 0.000\) &\(0.249\pm 0.001\) &\(0.170\pm 0.009\) &\(0.151\pm 0.087\)\\
          RF      &\(0.604\pm 0.005\) &\(0.970\pm 0.001\) &\(0.372\pm 0.004\) &\(0.252\pm 0.019\) &\(0.194\pm 0.049\)\\
          XGB     &\(0.650\pm 0.003\) &\(0.970\pm 0.001\) &\(0.344\pm 0.007\) &\(0.225\pm 0.026\) &\(\textbf{0.220}\pm 0.080\)\\
          MLP     &\(0.565\pm 0.011\) &\(0.955\pm 0.003\) &\(0.234\pm 0.018\) &\(0.041\pm 0.109\) &\(-0.644\pm 0.738\)\\
          TabPFN  &\(0.647\pm 0.003\) &\(\textbf{0.973}\pm 0.000\) &\(0.367\pm 0.006\) &\(0.090\pm 0.027\) &\(0.128\pm 0.089\)\\
          \hline
          OcMAE   &\(\textbf{0.669}\pm 0.005\) &\(0.972\pm 0.000\) &\(\textbf{0.387}\pm 0.007\) &\(\textbf{0.297}\pm 0.022\) &\(0.197\pm 0.020\)\\
          \bottomrule
        \end{tabular}
      \end{sc}
    \end{small}
  \end{center}
\end{table}

\subsection{Global Distributions}
\begin{figure}[h!]
  \centering
    \includegraphics[width=0.95\textwidth]{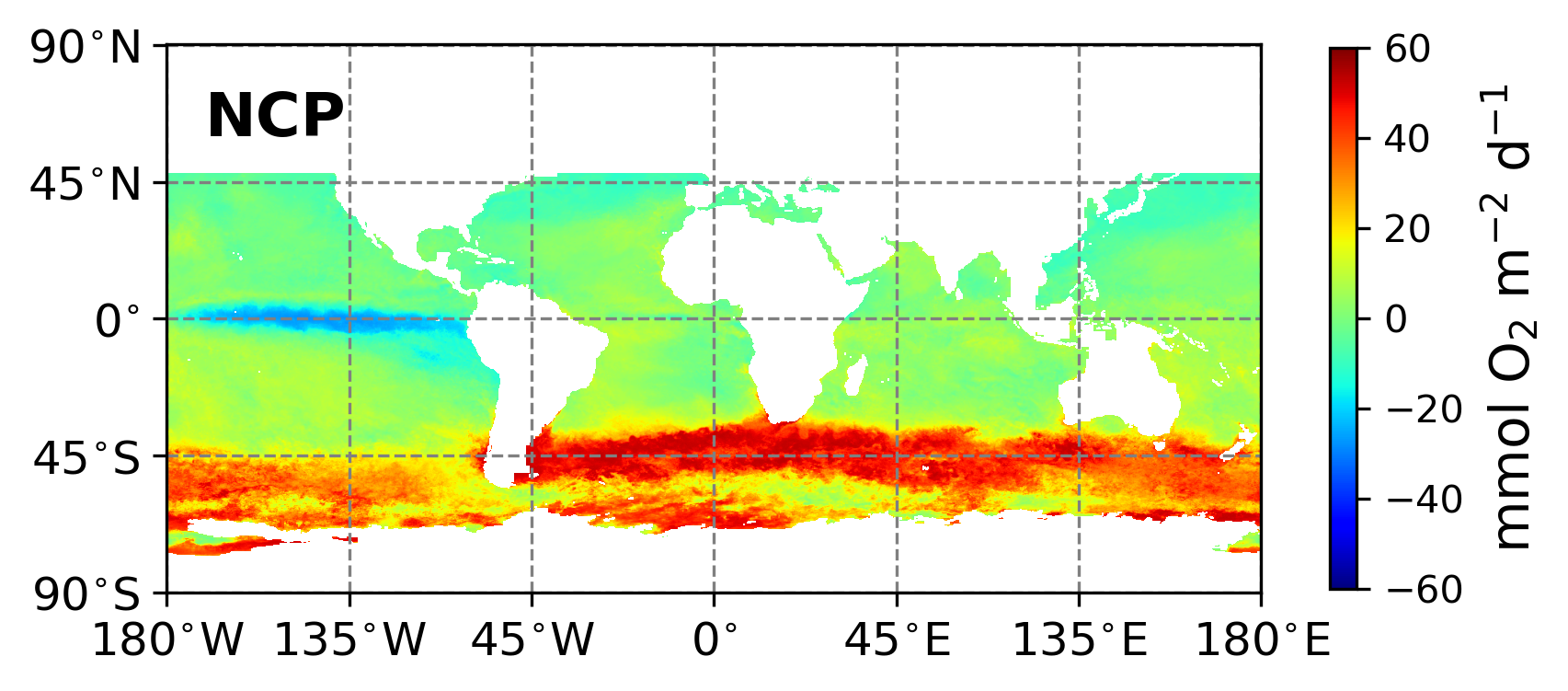}
    \caption{Global distribution of the first 8-day NCP in 2022 estimated by OcMAE.}
  \label{figure_global_ncp_map}
\end{figure}

\begin{figure}[h!]
  \centering
    \includegraphics[width=0.95\textwidth]{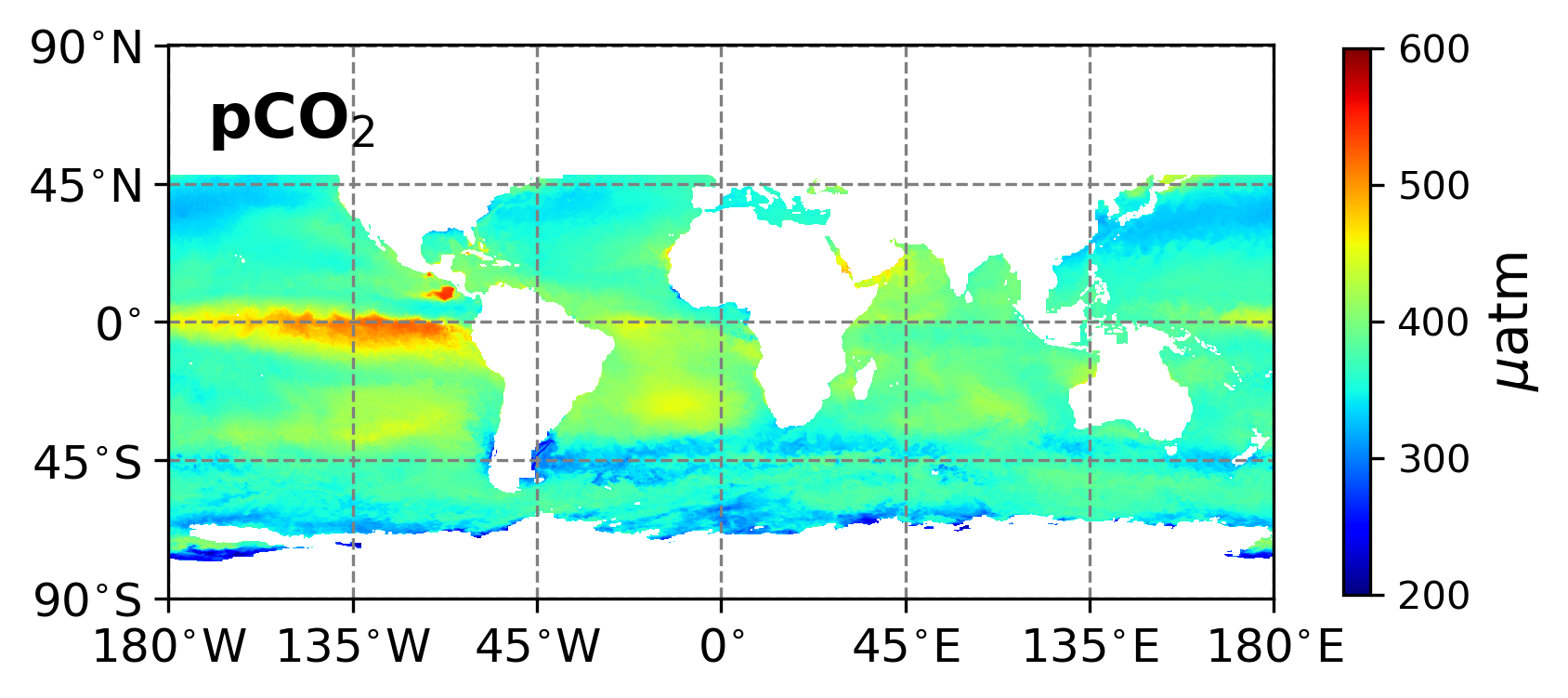}
    \caption{Global distribution of the first 8-day surface ocean $p$CO$_2$ in 2022 estimated by OcMAE.}
  \label{figure_global_co2_map}
\end{figure}

Figures~\ref{figure_global_ncp_map} and \ref{figure_global_co2_map} show the spatial distribution of the first 8-day NCP and surface ocean $p$CO$_2$ in 2022 estimated by the OcMAE. The spatial distributions for O$_2$, air–sea O$_2$ flux, and CR can be found in Appendix \ref{appendix-pred-ocmae-other-variables}. We do not report the distributions for the other tasks due to poor model performance. The spatial patterns of these estimates are broadly consistent with current understanding (e.g., \(p\)CO$_{2}$ by~\citet{Fay2024}), while also exhibiting notable discrepancies relative to benchmark models (Appendix \ref{appendix-pred-benchmark}). For example, models predict different NCP patterns in the eastern equatorial Pacific. These discrepancies highlight the need for continued improvements in predictive models to better constrain the spatiotemporal dynamics of these variables. We defer a detailed analysis of spatiotemporal patterns to future work.

\section{Discussion}
\label{session-discussion}
\textbf{Binning and embedding.} By discretizing continuous variables into tiers via a quantile-based binning strategy, OcMAE approximates the input-output mapping using a piecewise-constant function. This design can effectively capture high nonlinearities, reduce the impact of noise, and naturally accommodate missing values. The discretization strategy is analogous to the quantile-based binning used in tree methods such as XGB to approximate candidate split points \citep{Chen2016}. This approximation enables scalable learning on large datasets by reducing the search space for splits, while accurately approximating complex input-output relationships through fine-grained partitioning of the input space \citep{Chen2016}.

However, classical impurity-based tree methods are known to favor features with many categories or split points, leading to selection bias and potential overfitting \citep{Hothorn2006,Strobl2007}. While tree-based models address this challenge through techniques such as regularization (e.g., XGB) and bagging (e.g., RF) \citep{Breiman2001,Chen2016}, OcMAE provides a complementary approach by embedding discretized bins into a learnable representation space, which can be used for incorporating knowledge from large-scale satellite observations, allowing the model to capture higher-order nonlinearities and feature interactions by leveraging abundant satellite observations across the ocean.

\textbf{Self-supervised learning using large-scale satellite observations.} By factorizing a joint distribution as the product of conditional probability distributions, as commonly done in natural language modeling \citep{Bengio2003,Radford2019}, OcMAE can be interpreted as learning the representations that capture the spatiotemporal dynamics of oceanic tracers (e.g., Chl and SST) and the sensitivity of source-sink terms to the forcing variables. The dynamics is described by the tracer transport equation (see Appendix \ref{appendix-tracer-transport}), which encapsulates physical and biological (e.g., photosynthesis encoded in the source-sink term) processes. From this perspective, OcMAE also can be interpreted as learning an operator that approximates the underlying data-generating processes. The mathematical foundation of this approach is supported by the universal approximation \citep{Lu2021}. 

The representations learned from large-scale satellite observations can be viewed as a prior distribution for ocean biogeochemical processes from Bayesian perspective \citep{Grant2018,Gordon2019,Muller2022,Muller2024}, with downstream applications interpreted as inferring posterior distributions conditioned on the prior and likelihood from labeled datasets. This knowledge transfer through representations is critical for the global ocean biogeochemistry, where satellites provide massive global observations with a high spatiotemporal resolution over the past more than three decades, while most labeled datasets remain sparse (see Figures~\ref{figure_co2}-\ref{figure_n2_fix}).

\textbf{Ocean biogeochemistry prediction.} While prior knowledge improves the prediction across three of nine downstream tasks, it is most beneficial for tasks with a moderate number of labeled data and nonlinear input-output relationships. This observation is broadly consistent with Bayesian inference, where informative priors improve predictions when data are limited but still sufficient to constrain the posterior. The poor performance of OcMAE on NPP may reflect an uninformative or misaligned prior for this task. Meanwhile, RF and XGB remain strong baselines, demonstrating robust performance across downstream tasks, consistent with prior studies \citep{Hollmann2025,Gorishniy2021,Shwartz-Ziv2022}.

Satellite data are confined to the surface, missing subsurface information. For tasks with critical dependent variables not in the inputs, the system is analogous to a dynamical system with missing states, making predictions more dependent on initial states \citep{Brajard2020,Cheng2023}. This is consistent with poor performance on the nitrogen tasks \citep{Tang2019,Tang2023}. Some tasks (e.g., NPP) have sparse spatial coverage, warranting additional data collection and further investigation. Future work could improve model performance by incorporating additional input variables relevant to ocean biogeochemistry and key biogeochemical models (e.g., physics-informed neural networks \citep{Raissi2019,Cranmer2020}). Finally, global distributions estimated by different algorithms exhibit substantial discrepancies, highlighting the need for improved understanding of ocean biogeochemical processes that are critical to the changing climate. 

\section{Conclusion}
OcMAE improves predictive accuracy on three ocean biogeochemistry regression tasks: surface ocean $p$CO$_2$, air-sea O$_2$ flux, and NCP, by learning representations of ocean biogeochemical processes from large-scale satellite observations spanning 2003-2023. This is achieved through two key components. First, OcMAE discretizes continuous satellite observations into discrete bins, facilitating representation learning while naturally accommodating missing values. Second, it leverages large-scale satellite observations for self-supervised pretraining, enabling the model to learn informative representations of underlying biogeochemical processes. Furthermore, we establish a connection between masked reconstruction and the tracer transport equation, providing a physical interpretation of the learned representations and their relevance to ocean biogeochemical processes.

Despite these improvements, tree-based models remain competitive and achieve stronger performance on certain downstream tasks, such as NPP. This highlights the potential for further improving the transferability of pretrained representations across different biogeochemical prediction tasks. Although developed for ocean biogeochemistry, the proposed paradigm is broadly applicable to other spatiotemporal prediction problems. Future work could further improve predictive performance by integrating explicit biogeochemical process models and additional data modalities that more comprehensively characterize the underlying data-generating processes.

\newpage

\subsubsection*{Acknowledgments}
We acknowledge SOCAT for the \(p\)CO$_2$ data, BGC-Argo program for the O$_2$ observations, NASA for the satellite observations, and the community for sharing their datasets including O$_2$/Ar, GPP and CR estimated from light-dark bottle observations, and marine N$_2$ fixation rate. This work has been finally supported by The National Natural Science Foundation of China (NSFC; NO.42676228).

\bibliographystyle{iclr2027_conference}
\bibliography{references_neurips2026}

\newpage
\appendix
\section{Satellite Remote Sensing Data}
\label{appendix-pretaining-data}
We constructed a global oceanic satellite dataset for model pretraining. Table \ref{tab-satellite-data} shows satellite products included in the dataset: oceanic chlorophyll concentration (Chl), sea surface temperature (SST), photosynthetically active radiation (PAR), and wind vectors (including wind speed and horizontal and vertical components) spanning from 2003 to 2023. Daily L3 mapped Chl, SST, and PAR products from MODIS-Aqua were obtained from the NASA Ocean Color website (\url{https://oceancolor.gsfc.nasa.gov/}). Wind vectors were downloaded from the CCMP dataset (\url{https://www.remss.com/measurements/ccmp/}). NCEP sea level pressure reanalysis data, with a spatial resolution of \(2.5^{\circ} \times 2.5^{\circ}\) and a temporal resolution of 6-hour, was used for calculating air-sea O$_{2}$ flux and downloaded from (\url{https://psl.noaa.gov/data/gridded/data.ncep.reanalysis.html}). Chl, SST, PAR, and Wind vectors were resampled to an 8-day temporal resolution and a spatial resolution of \(0.083^{\circ} \times 0.083^{\circ}\). Mixed layer depth (MLD) cannot be directly measured by satellites. Although sea surface salinity (SSS) can now be estimated from satellite measurements, these estimates remain uncertain at high latitudes. Therefore, we used monthly SSS and MLD estimates derived from a previous study \citep{Holte2017}. For each image cube, monthly SSS and MLD values were matched to 8-day averages based on the closest location and date. 

Due to computational constraints, we did not directly utilize the complete satellite observations in the world's oceans for model pretraining. Instead, we randomly sampled \(10\%\) of the data points from each 8-day average to construct a representative set of image cubes. This sampling rate leads to over 500,000 image cubes per 8-day period, which is comparable to the number obtained by uniformly sampling the data at a spatial interval of every 3 pixels. This sampling rate balances computational feasibility with data representativeness. Each image cube comprises eight sub-cubes corresponding to Chl, SST, PAR, Wind speed, Wind U, Wind V, SSS, and MLD. The Chl, SST, PAR, and wind vectors sub-cubes are represented as \(3 \times 3 \times 3\) arrays (rows \(\times\) columns \(\times\) channels), where channels correspond to the number of consecutive 8-day average. The SSS and MLD sub-cubes, available at monthly temporal resolution, are represented as \(3 \times 3 \times 1\) arrays. Each image cube is further associated with its geographical coordinates (i.e., latitude and longitude) to capture geographic variability and acquisition time (i.e., day of year) to represent seasonality. This sampling procedure results in over 500 million \(3 \times 3 \times 20\) image cubes covering the world’s oceans from 2003 to 2023. 

Each feature is discretized into 1024 quantile-based bins using cut points derived from satellite observations in five representative years (2003, 2008, 2013, 2018, and 2023), selected based on the balance between temporal coverage and computational constraints. Each sub-cube (i.e., satellite product) is discretized and shares the same cutting points. The day-of-year variable contains 46 unique categories on an 8-day time scale. Missing values in individual features are treated as separate bins. In total, the pretraining dataset contains 8246 unique discretized bins (i.e., vocabulary) which will be embedded into \(D\)-dimensional feature vectors.

Notably, no data augmentation is applied to our input variables, as satellite observations have inherent physical meaning, and geometric transformations such as rotation or flipping could introduce artifacts. As we have massive large-scale satellite remote sensing observations, we can simulate data augmentation by increasing the sampling rate for each 8-day data (see session \ref{session-alation-study}).

\begin{table}[t]
  \caption{Data products for model pretraining. \textit{Ocean Color} dataset can be downloaded from \url{https://oceancolor.gsfc.nasa.gov/}. \textit{CCMP} dataset can be downloaded from \url{https://www.remss.com/measurements/ccmp/}. \textit{Chl} denotes chlorophyll concentration at the surface ocean. \textit{SST} denotes sea surface temperature. \textit{PAR} denotes photosynthetically active radiation. \textit{MLD} denotes mixed layer depth that is defined based on the density threshold (\(0.03 \ kg \ m^{-3}\)), and derived from temperature and salinity profiles measured by BGC-Argo floats. \textit{SSS} denotes sea surface salinity. \textit{Monthly climatology} is calculated as the average of all measurements in the corresponding month.}
  \label{tab-satellite-data}
  \begin{center}
    \begin{small}
      \begin{sc}
        \begin{tabular}{lcccccr}
          \toprule
          Product      & Spatial res.                            & Temporal res.          & Time length   & Source\\
          \midrule
          Chl          & \(0.083^{\circ} \times 0.083^{\circ}\)  & 1-day                  & 3             & Ocean Color\\
          SST          & \(0.083^{\circ} \times 0.083^{\circ}\)  & 1-day                  & 3             & Ocean Color\\
          PAR          & \(0.083^{\circ} \times 0.083^{\circ}\)  & 1-day                  & 3             & Ocean Color\\
          Wind speed   & \(0.25^{\circ} \times 0.25^{\circ}\)    & 6-hour                 & 3             & CCMP\\
          Wind U       & \(0.25^{\circ} \times 0.25^{\circ}\)    & 6-hour                 & 3             & CCMP\\
          Wind V       & \(0.25^{\circ} \times 0.25^{\circ}\)    & 6-hour                 & 3             & CCMP\\
          MLD          & \(1^{\circ} \times 1^{\circ}\)          & Monthly climatology    & 1             & \cite{Holte2017}\\  
          SSS          & \(1^{\circ} \times 1^{\circ}\)          & Monthly climatology    & 1             & \cite{Holte2017}\\
          \bottomrule
        \end{tabular}
      \end{sc}
    \end{small}
  \end{center}
  \vskip -0.1in
\end{table}

\section{Downstream Task}
\label{appendix-downstream-task}
\begin{figure}[h!]
  \centering
    \includegraphics[width=0.95\textwidth]{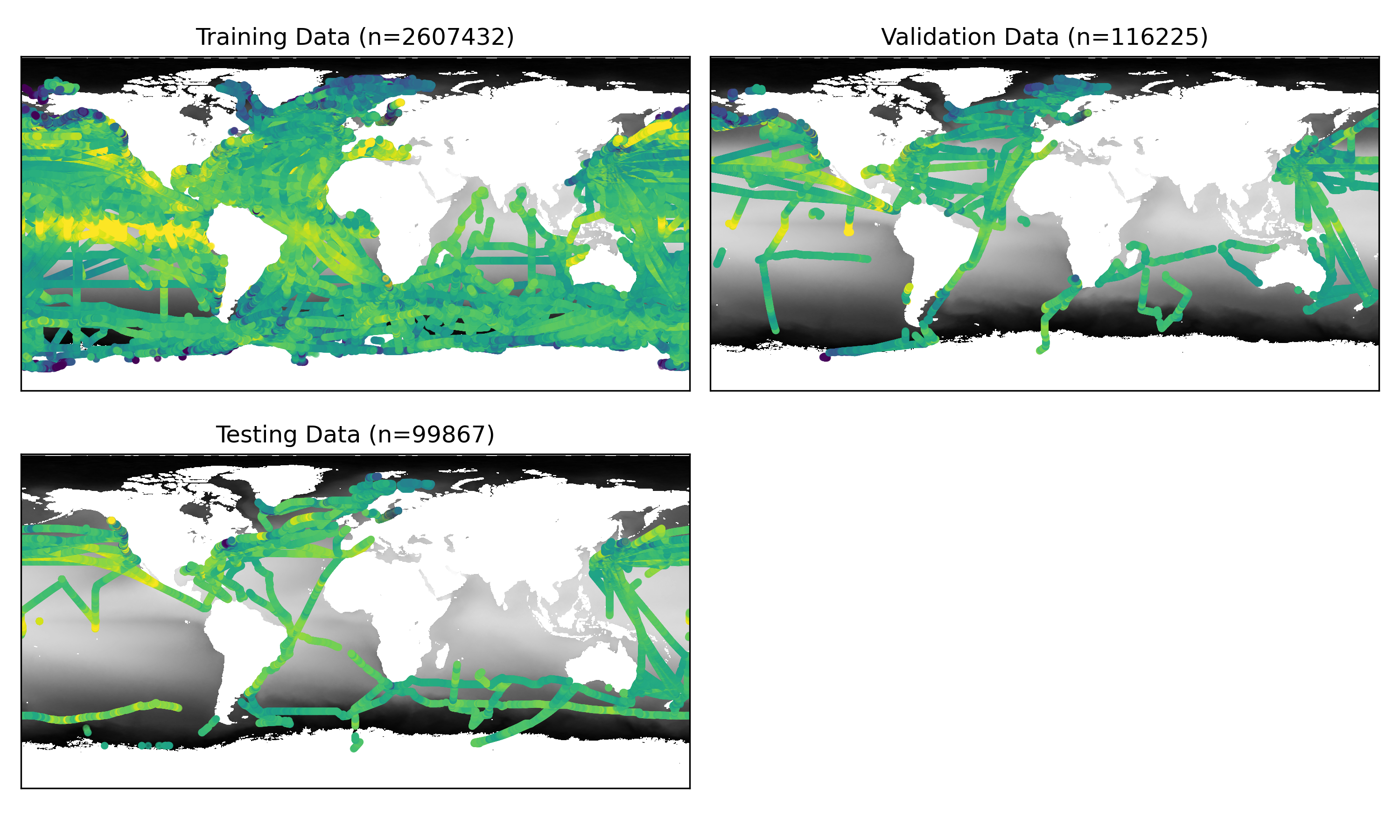}
    \caption{Locations of the \(p\)CO$_2$ measurements used for training (2002-2021), validation (2022), and testing datasets (2023). Data points are color-coded according to the corresponding \(p\)CO$_2$ at the surface ocean. The gray background is monthly sea surface temperature (SST) in August.}
  \label{figure_co2}
\end{figure}

\begin{figure}[h!]
  \centering
    \includegraphics[width=0.95\textwidth]{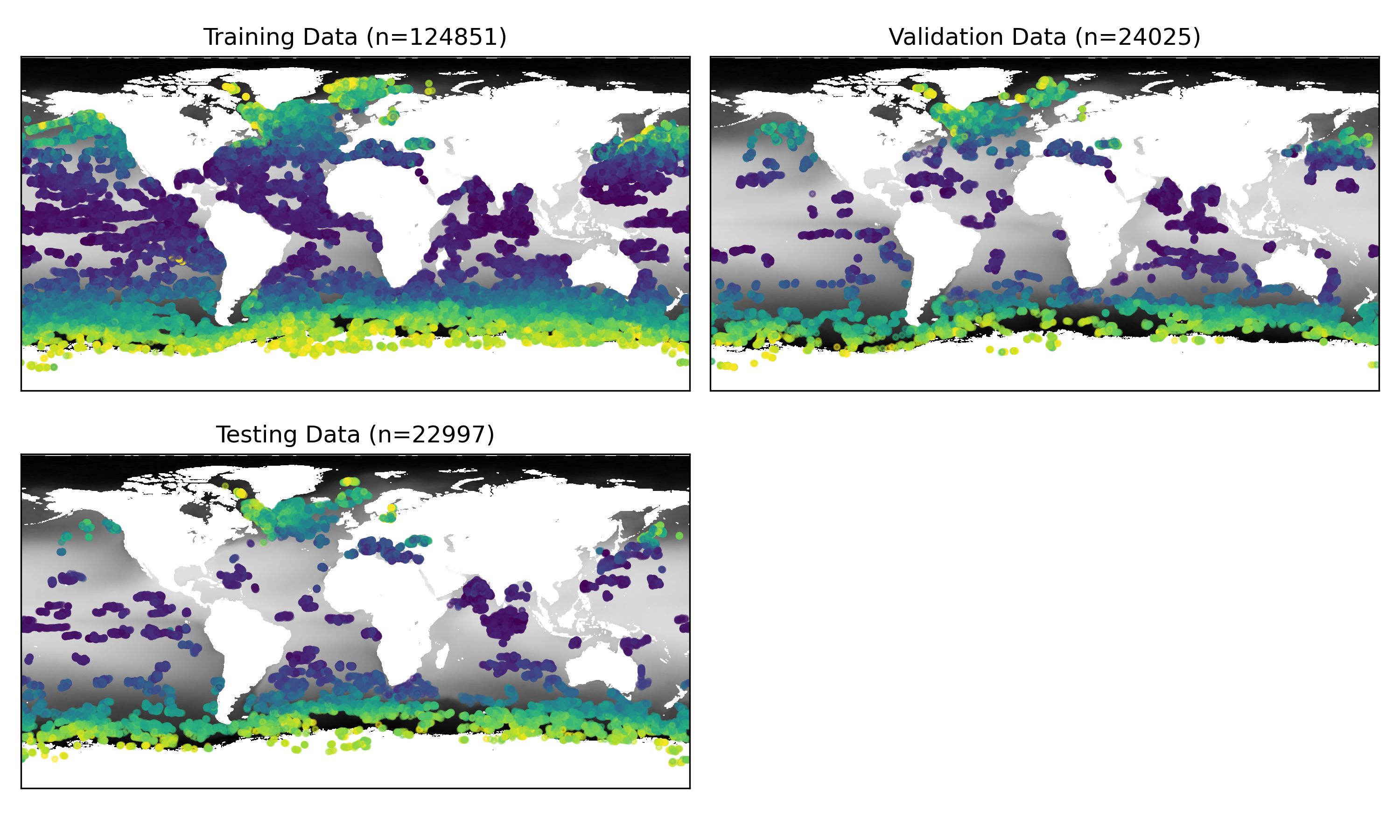}
    \caption{Locations of the O$_2$ measurements used for training (others), validation (2016-2017), and testing (2018-2019) datasets. Data points are color-coded according to the corresponding surface-ocean O$_2$ concentrations. The gray background represents monthly sea surface temperature (SST) in August.}
  \label{figure_o2}
\end{figure}

\begin{figure}[h!]
  \centering
    \includegraphics[width=0.95\textwidth]{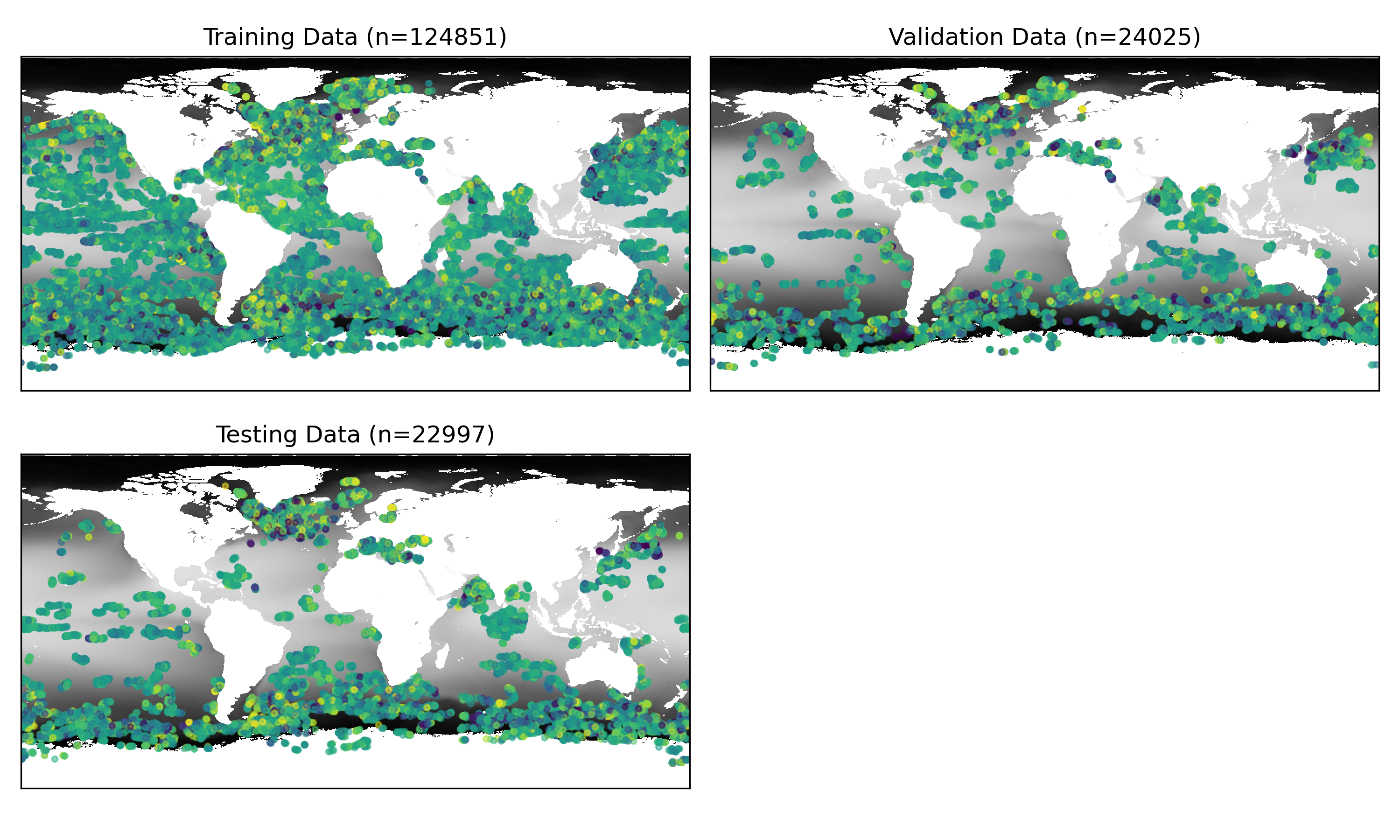}
    \caption{Locations of the air-sea O$_2$ flux used for training (others), validation (2016-2017), and testing (2018-2019) datasets. Data points are color-coded according to the corresponding air-sea O$_2$ fluxes. The gray background is monthly sea surface temperature (SST) in August.}
  \label{figure_o2_flux}
\end{figure}

\begin{figure}[h!]
  \centering
    \includegraphics[width=0.95\textwidth]{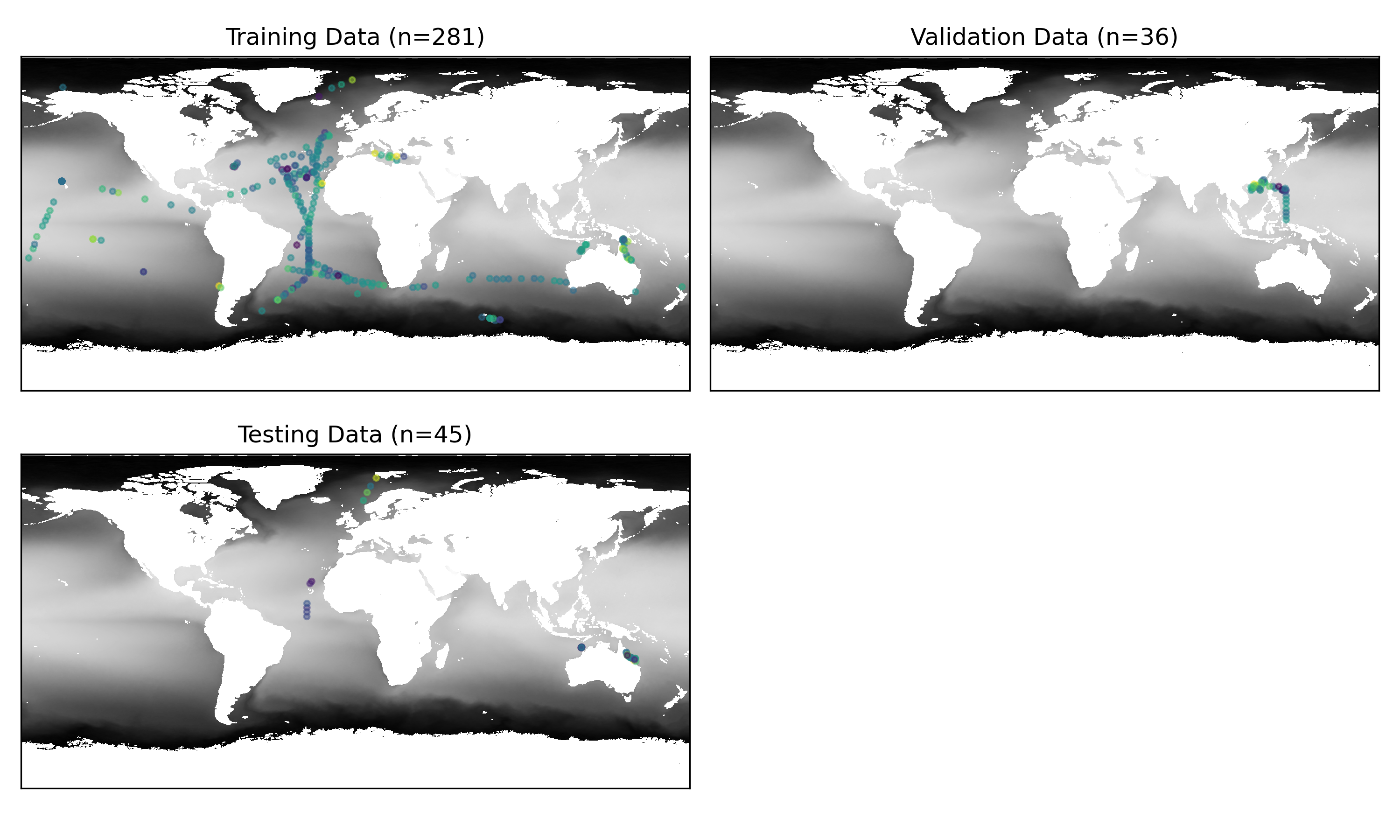}
    \caption{Locations of the gross primary production (GPP) measurements used for training (others), validation (2012-2019), and testing (2009-2010) datasets. Data points are color-coded with the corresponding GPP values. The gray background represents monthly sea surface temperature (SST) in August.}
  \label{figure_gpp_int_zeu}
\end{figure}

\begin{figure}[h!]
  \centering
    \includegraphics[width=0.95\textwidth]{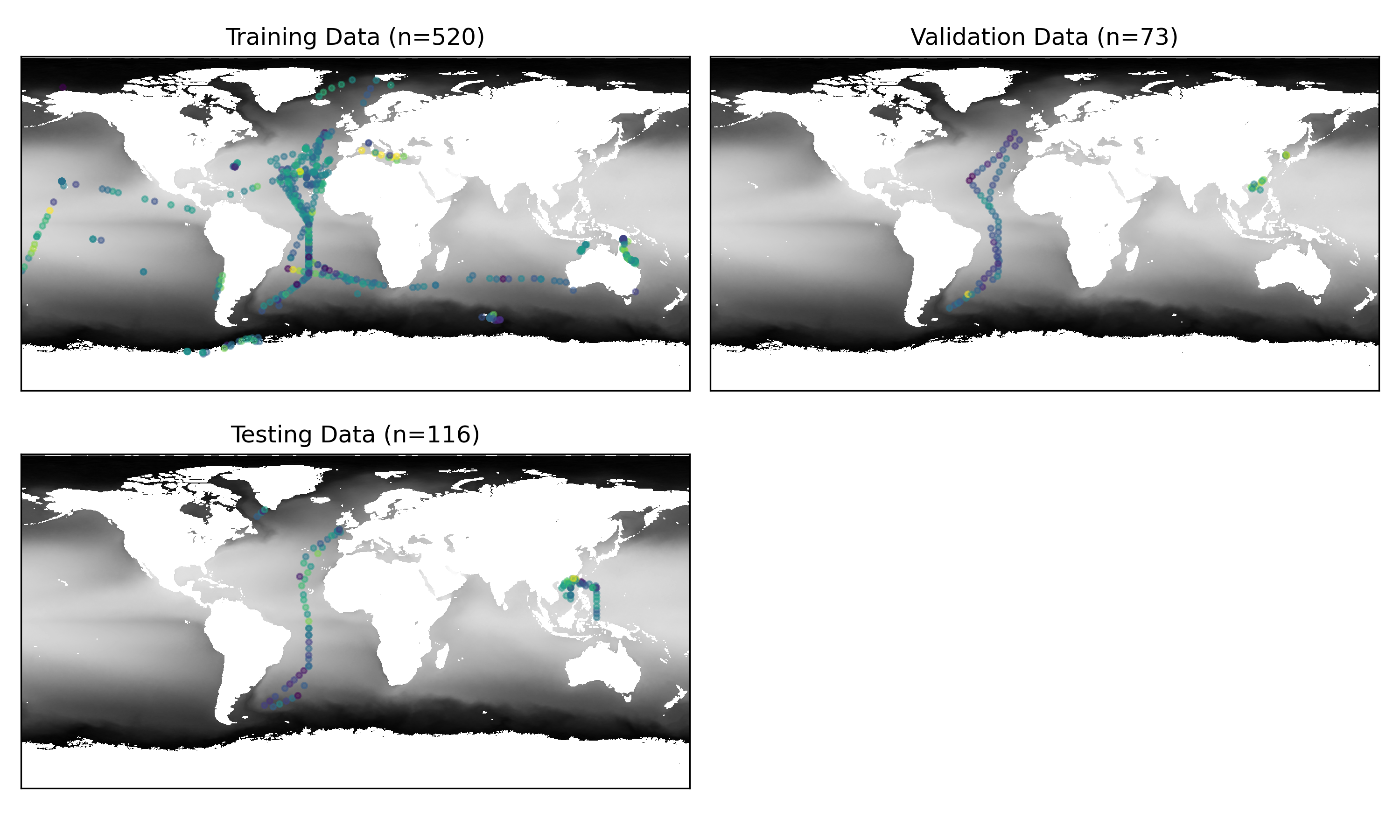}
    \caption{Locations of the community respiration (CR) measurements used for training (others), validation (2012-2013), and testing (2014-2019) datasets. Data points are color-coded according to the corresponding CR values. The gray background is monthly sea surface temperature (SST) in August.}
  \label{figure_cr_int_zeu}
\end{figure}

\begin{figure}[h!]
  \centering
    \includegraphics[width=0.95\textwidth]{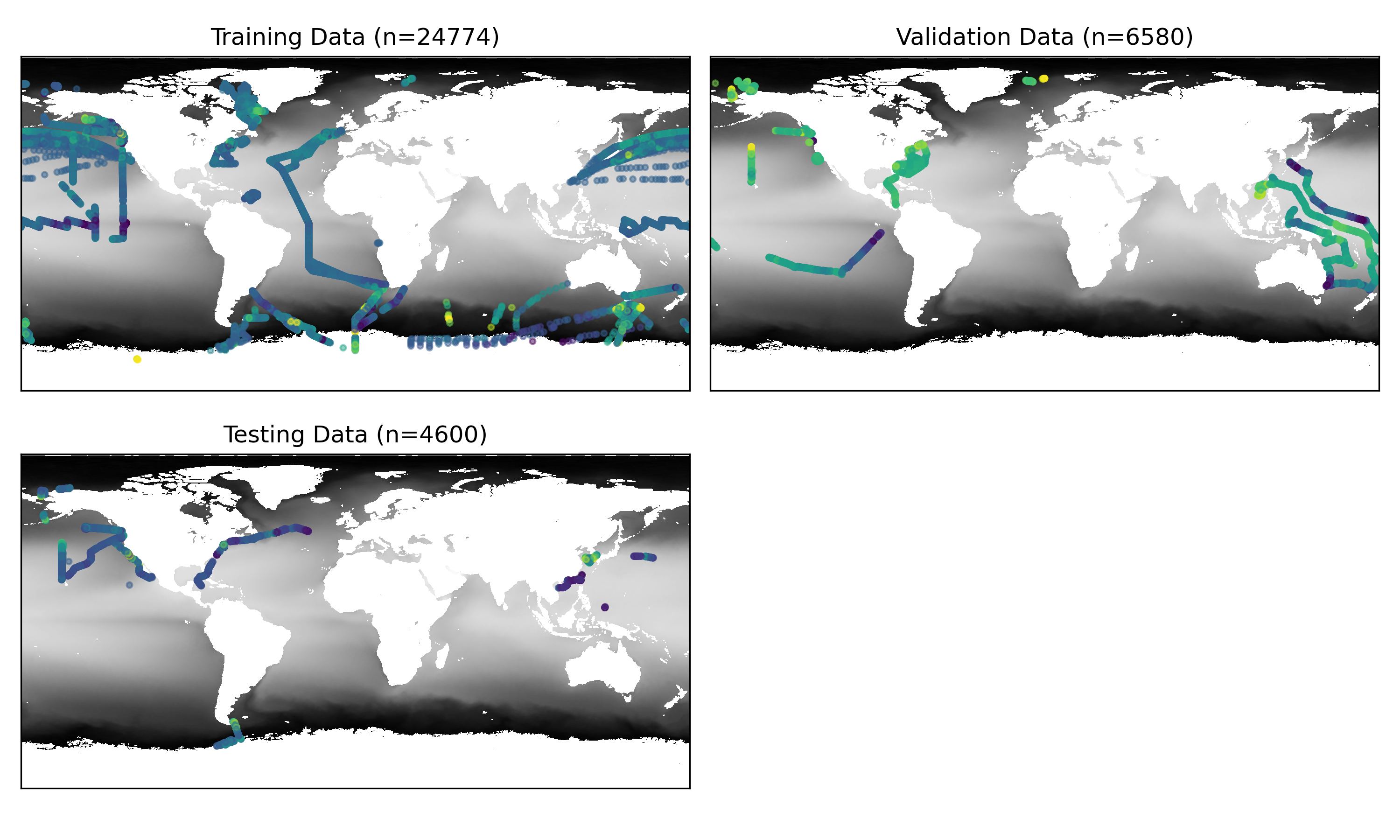}
    \caption{Locations of the net community production (NCP) measurements used for training (others), validation (2016-2017), and testing (2018-2019) datasets. Data points are color-coded according to the corresponding NCP values. The gray background is monthly sea surface temperature (SST) in August.}
  \label{figure_bio_flux}
\end{figure}

\begin{figure}[h!]
  \centering
    \includegraphics[width=0.95\textwidth]{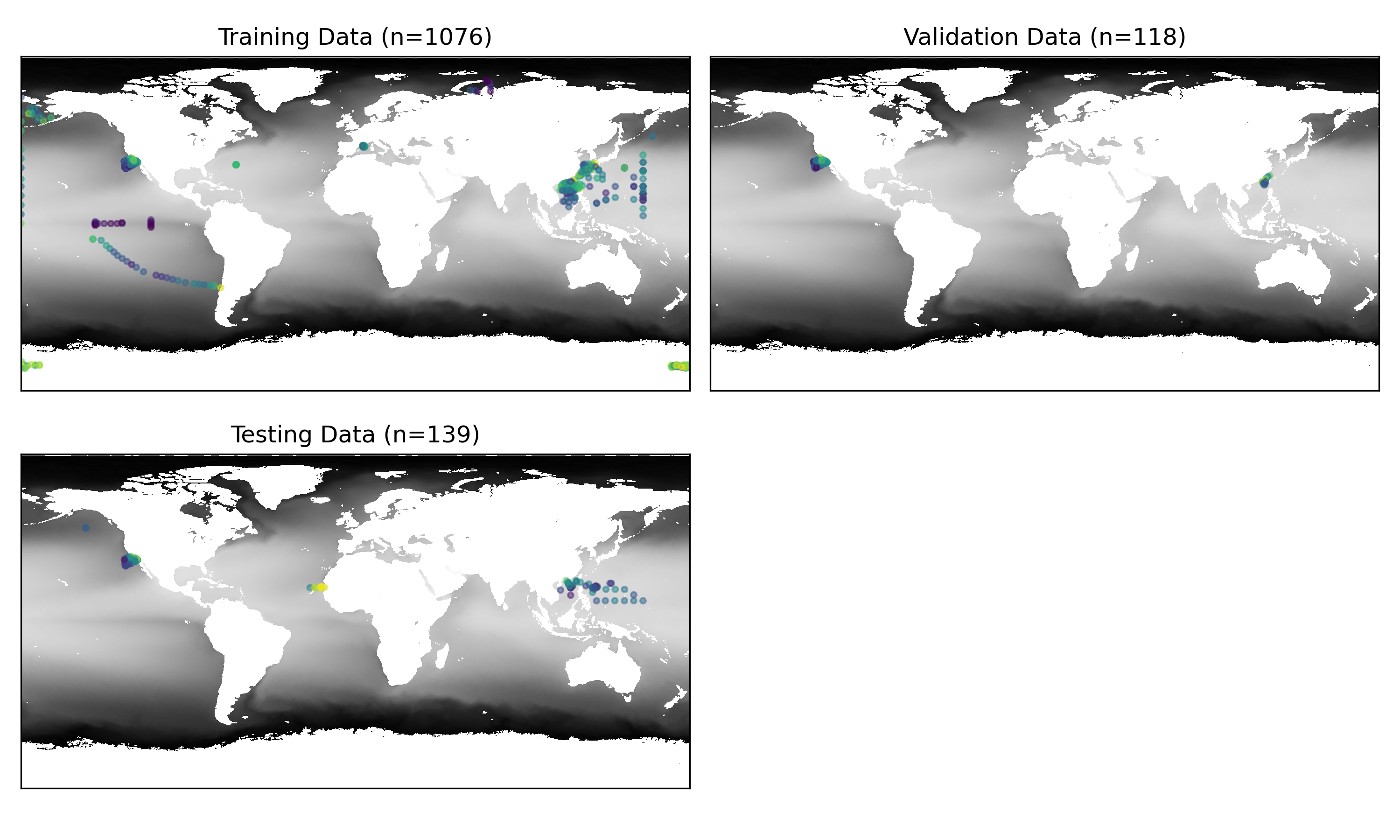}
    \caption{Locations of the net primary production (NPP) measurements used for training (others), validation (2016-2017), and testing (2018-2019) datasets. Data points are color-coded according to the corresponding NPP values. The gray background represents monthly sea surface temperature (SST) in August.}
  \label{figure_npp}
\end{figure}

\begin{figure}[h!]
  \centering
    \includegraphics[width=0.95\textwidth]{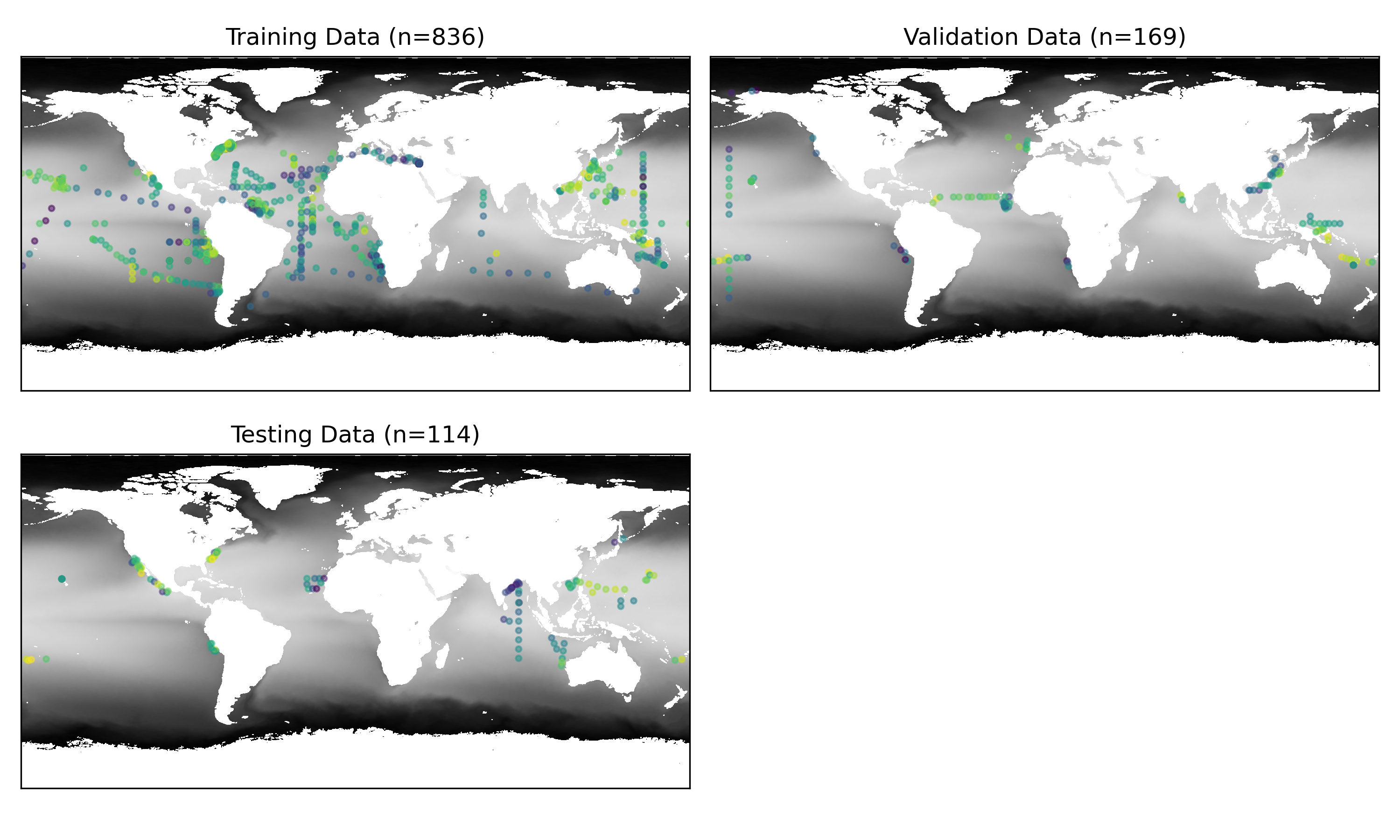}
    \caption{Locations of the N$_2$ fixation rate measurements used for training (others), validation (2013-2015), and testing (2016-2019) datasets. Data points are color-coded according to the corresponding N$_2$ fixation rates. The gray background represents monthly sea surface temperature (SST) in August.}
  \label{figure_n2_fix}
\end{figure}

\begin{figure}[h!]
  \centering
    \includegraphics[width=0.95\textwidth]{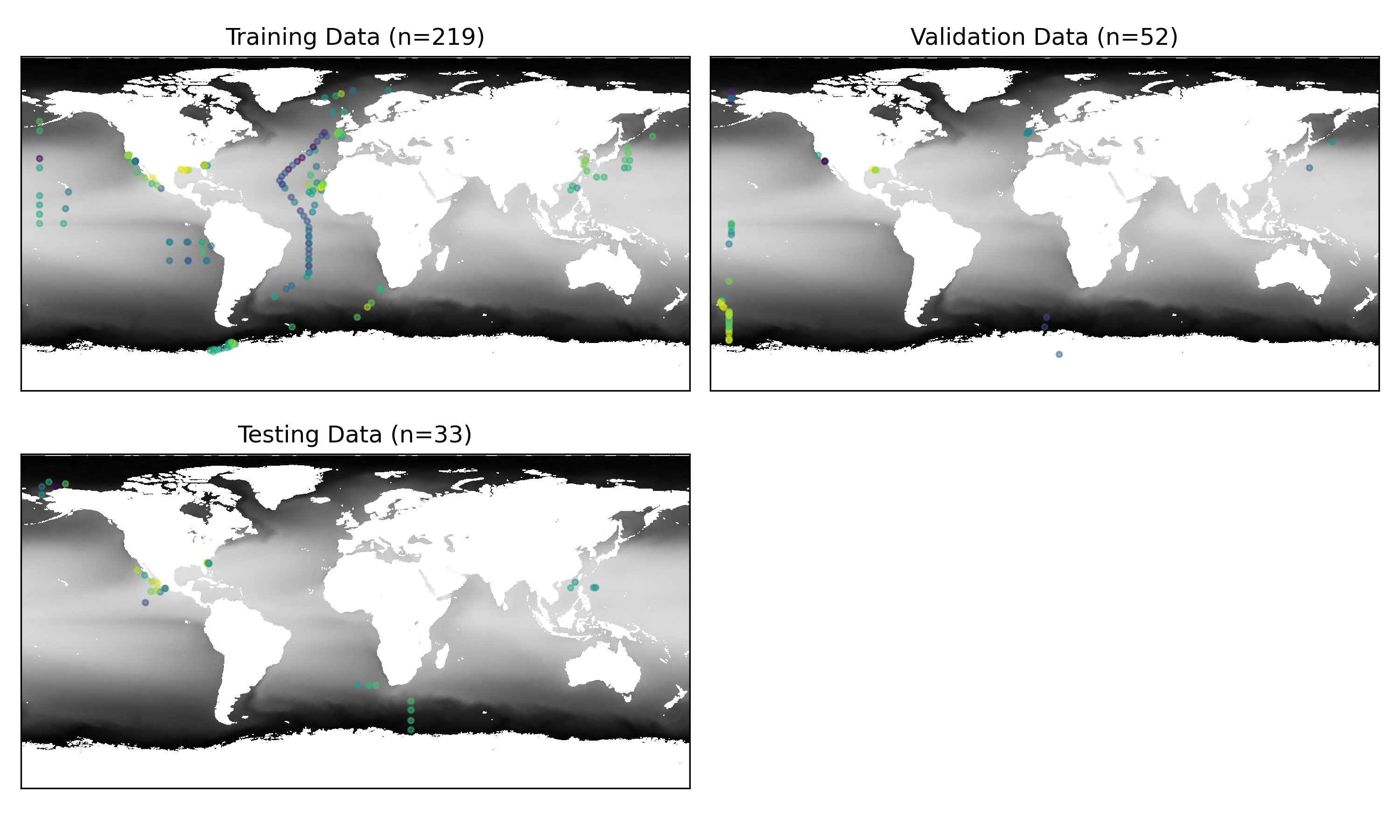}
    \caption{Locations of nitrification measurements used for training (others), validation (2016), and testing (2017-2019) datasets. Data points are color-coded according to the corresponding nitrification values. The gray background represents monthly sea surface temperature (SST) in August.}
  \label{figure_nitrification}
\end{figure}

We constructed nine downstream prediction tasks spanning the carbon, oxygen, organic matter (i.e., metabolism), and nitrogen cycles. For the carbonate system, we used surface ocean $p$CO$_2$. For the oxygen cycle, we used surface ocean O$_2$ concentration and air-sea O$_2$ flux. For the ocean metabolism, we used NCP integrated over the mixed layer, as well as GPP, NPP, and CR integrated over the euphotic zone. For the nitrogen cycle, we used marine N$_2$ fixation rates and nitrification rates. The spatial distributions of sample locations are shown in Figures~\ref{figure_co2}-\ref{figure_nitrification}. The number of records for each task is reported in Table~\ref{tab-finning-data}.

\textbf{Surface ocean \(p\)CO$_2$ observations}. The SOCATv2025 of \(p\)CO$_2$ was downloaded from a global dataset shared by the community online \url{https://socat.info/}. We used corrected estimates of the in-situ surface ocean CO$_2$ fugacity (\(f\)CO$_2$) that has very small difference from the \(p\)CO$_2$. We removed observations with values lower than 50 \(\mu\)atm or higher than 650 \(\mu\)atm. We gridded the measurements to \(0.083^{\circ}\times 0.083^{\circ}\) in space and 8-day average in time. The locations of pre-processed data points can be found in Figure~\ref{figure_co2}. This resolution in space and time matches satellite remote sensing data. Details on the SOCAT dataset can be found in \cite{Bakker2016}. 

\textbf{Surface ocean O$_2$ concentration}. The observations of dissolved O$_2$ at the surface ocean were extracted from the global BGC-Argo dataset \url{ftp://usgodae.org/pub/outgoing/argo}. We only retained high-quality measurements with quality-control label of 1. As water in the mixed layer actively interacts with the atmosphere, we calculated surface ocean O$_2$ concentration as the average of observations within the MLD, where the density difference from the 10m depth is greater or equal to 0.03 \(kg\,m^{-3}\). The vertical profiles of density were calculated from temperature and salinity profiles and sea-level pressure. Similarly, dissolved O$_2$ measurements were gridded to \(0.083^{\circ}\times 0.083^{\circ}\) in space and 8-day average in time to match satellite remote sensing observations. The locations of O$_2$ concentrations are shown in Figure~\ref{figure_o2}. Details on the BGC-Argo data can be found in \cite{Wong2020}. While O$_2$ at the ocean surface is dominated by solubility and is influenced by temperature and salinity, O$_2$ at the ocean surface is usually well predicted by temperature. So, this task is easy among the downstream tasks.

\textbf{Air-sea O$_2$ flux}. Measurements of air-sea O$_2$ flux were calculated from the BGC-Argo dataset. We derived dissolved O$_2$ estimates by averaging measurements over the mixed layers from the BGC-Argo dataset. Then, we estimated O$_2$ supersaturation by removing O$_2$ solubility, which was estimated from temperature and salinity profiles and sea-level pressure, from dissolved O$_2$ observations. Finally, we estimated air-sea O$_2$ flux using O$_2$ supersaturation and air-sea gas exchange velocity parameterized by wind speed at 10 m above the sea surface. Air-sea O$_2$ flux estimates were further gridded to \(0.083^{\circ}\times 0.083^{\circ}\) in space and 8-day average in time. The locations of air-sea O$_2$ fluxes are shown in Figure~\ref{figure_o2_flux}. 

\textbf{Oceanic GPP}. Oceanic GPP profiles were extracted from a prior study~\citep{Huang2021}. Using these profiles, we estimated oceanic GPP integrated over the euphotic depth, where the PAR is reduced to \(1\%\) of the surface value and is calculated from surface Chl. GPP observations were further gridded to \(0.083^{\circ}\times 0.083^{\circ}\) in space and 8-day average in time. GPP observations have been transformed to a logarithmic space as the measurements approximately follow log-normal distribution. The locations of GPP are shown in Figure~\ref{figure_gpp_int_zeu}. 

\textbf{Oceanic CR}. Oceanic CR profiles were extracted from \citet{Huang2021} and \citet{Robinson2026} (\url{https://www.bodc.ac.uk/data/published_data_library/catalogue/10.5285/4b2a5ac6-b6db-c98e-e063-7086abc040c6}). To ensure data consistency, We only retained profiles measured through the light-dark bottle approach in \citet{Robinson2026}. Using these profiles, we estimated oceanic CR integrated over the euphotic depth as GPP. The preprocessed CR observations were further gridded to \(0.083^{\circ}\times 0.083^{\circ}\) cells in space and 8-day average in time. CR observations have been transformed to a logarithmic space as the measurements approximately follow log-normal distribution. The locations of CR are shown in Figure~\ref{figure_cr_int_zeu}. 

\textbf{Oceanic NCP}. Air-sea biological oxygen flux (i.e., NCP) is the balance between GPP and CR (i.e, NCP=GPP-CR). NCP measurements were calculated using dissolved O$_2$ and Argon (Ar) ratio (i.e., O$_2$/Ar) measurements. The key idea of O$_2$/Ar method is to extract O$_2$ due to biology by leveraging similar solubility properties between O$_2$ and Ar and removing physical component through their element ratio. The measurements were obtained from \citet{Li2016} and were recently updated for another independent research. There are over 2,000,000 NCP estimates calculated from raw O$_2$/Ar measurements which are highly correlated in space and time. They are gridded to \(0.083^{\circ}\times 0.083^{\circ}\) in space and 8-day average in time to reduce correlations. More details on the NCP data can be found in \citet{Li2016}. The locations of NCP are shown in Figure~\ref{figure_bio_flux}. NCP is influenced by factors including temperature, nutrient, light, and community. It is typically a nonlinear function of input variables, as documented in \citet{Li2016}. Therefore, it is one of the difficult downstream tasks.

\textbf{Oceanic NPP}. Oceanic NPP observations integrated over the euphotic zone were obtained from an independent study~\citep{Chen2026}. Based on the typical range of NPP in the world's oceans, we retained values within \([50,2000]\) mg C m$^{-2}$ day$^{-1}$, thereby removing some extreme values primarily from coastal regions (36 data points). The observations were gridded to a spatial resolution of \(0.083^{\circ}\times 0.083^{\circ}\) and an 8-day average temporal resolution. The observations were further transformed to a logarithmic space as their distribution is approximately log-normal distribution. The locations of NPP observations are shown in Figure~\ref{figure_npp}. 

\textbf{Marine N$_2$ fixation rate}. We used the dataset of marine N$_2$ fixation rate compiled by a recent study \citep{Shao2023}. The dataset was downloaded online (\url{https://doi.org/10.6084/m9.figshare.21677687}). Among different measurements in this dataset, we used the 1,806 marine N$_2$ fixation measurements typically integrated over the euphotic zone. These measurements were gridded to \(0.083^{\circ}\times 0.083^{\circ}\) in space and 8-day average in time. The locations of N$_2$ fixation rates are shown in Figure~\ref{figure_n2_fix}. More details on the marine N$_2$ fixation data set can be found in \cite{Shao2023}. N$_2$ fixation rates have been transformed to a logarithmic space as the measurements approximately follow log-normal distribution. Marine N$_2$ fixation is poorly constrained and under sampled across the world's oceans. Therefore, it is a very difficult task. 

\textbf{Marine nitrification}. We used the dataset of marine nitrification rate compiled by a recent study \citep{Tang2023}. The dataset was downloaded online (\url{https://doi.org/10.5281/zenodo.8355912}). We used the 2,417 observations of volumetric ammonia oxidation. We retained observations with complete date, valid observations, and the maximum for a given location and date. These measurements were further gridded to \(0.083^{\circ}\times 0.083^{\circ}\) in space and 8-day average in time. The locations of nitrification are shown in Figure~\ref{figure_nitrification}. More details on the marine nitrification data set can be found in \citet{Tang2023}. Nitrification rates have been transformed to a logarithmic space as the measurements approximately follow log-normal distribution. Marine nitrification is poorly constrained and under sampled across the world's oceans. Therefore, it is also a very difficult task. 

Each data point is aligned to input variables based on the center of image cube (i.e., data for pretraining) in space and time. We cleaned the matched data by removing records with missing data more than \(20\%\) in input variables. We normalized output variables using z-score. Then, we binned the input variables using the cutting points used in the pretraining and built the training datasets. We did not build our training, validation, and test datasets by randomly splitting the corresponding data. Instead, We split the corresponding data based on years, minimizing the correlation among these datasets, which are critical in geographical data (i.e., the first law of geography). Years were selected to provide around \(10\%\) of the data points for validation, \(10\%\) of the data points for testing, and the remaining for training. The training, validation, and test datasets for each compared task are shown in Table~\ref{tab-finning-data} and Figure~\ref{figure_co2}-\ref{figure_nitrification}. 

\begin{table}[t]
  \caption{Training, validation, and test datasets for \(p\)CO$_2$, surface-ocean O$_2$ concentration, air-sea O$_2$ flux, NCP, NPP, GPP, CR, N$_2$ fixation rate, and nitrification, respectively. z-score is to remove the mean, normalized by the standard deviation.}
  \label{tab-finning-data}
  \begin{center}
    \begin{small}
      \begin{sc}
        \begin{tabular}{lcccccccr}
          \toprule
          Dataset            & Training   & Validation  & Test    & Total      & Transform  & z-score\\
          \midrule
          \(p\)CO$_2$        & 2,607,432  & 116,225     & 99,867  & 2,823,524  & NO         & Yes\\
          \hline
          O$_2$              & 124,851    & 24,025      & 22,997  & 171,873    & NO         & Yes\\
          Air-sea O$_2$ flux & 124,851    & 24,025      & 22,997  & 171,873    & NO         & Yes\\
          \hline
          NCP                & 24,774     & 6,580       & 4,600   & 35,954     & NO         & Yes\\
          NPP                & 1,076      & 118         & 139     & 1,333      & Log        & Yes\\
          CR                 & 520        & 73          & 116     & 709        & Log        & Yes\\
          GPP                & 281        & 36          & 45      & 362        & Log        & Yes\\
          \hline
          N$_2$ fixation     & 836        & 169         & 114     & 1,119      & Log        & Yes\\ 
          Nitrification      & 219        & 52          & 33      & 304        & Log        & Yes\\
          \bottomrule
        \end{tabular}
      \end{sc}
    \end{small}
  \end{center}
\end{table}

\section{Model Variants}
\label{appendix-model-variants}
The encoder of the base model is a 16-layer Transformer with a hidden size of 64 and 4 attention heads. Each discretized bin is embedded as a 64-dimensional vector. The decoder is a 2-layer Transformer with a hidden size of 32 and 2 attention heads. Each feed-forward network contains 256 hidden units. Each model variant uses these values unless otherwise specified in Table~\ref{appendix-table-model-variants}.

\begin{table}[t]
  \caption{Model variant configurations. $\textit{Encoder}$ denotes the number of encoder layers; $\textit{Bins}$ the number of discretization bins used to partition each input variable; $\textit{Dimension}$ the embedding dimension per bin; $\textit{Sampling}$ the proportion of pixels randomly sampled from each 8-day average image; $\textit{Image size}$ the spatial dimensions of the input (row$\times$column); and $\textit{Time length}$ the number of consecutive 8-day averages for input variable SST, Chl, PAR, Wind speed, Wind U, and Wind V. The number of inputs for MLD and SSS does not change. NO$\_$Pre represents the model variant without pretraining step. NO$\_$Bin represents the model variant trained without binning (i.e., using continuous inputs).}
  \label{appendix-table-model-variants}
  \begin{center}
    \begin{small}
      \begin{sc}
        \begin{tabular}{lcccccccr}
          \toprule
          Model           &Encoder    &Bins         &Dimension      &Sampling       &Image size      &Time length   \\
          \midrule
          Base            &16         &1024         &64             &10$\%$         &\(3\times 3\)   &3           \\
          \hline
          BIN32           &16         &32           &64             &10$\%$         &\(3\times 3\)   &3           \\
          BIN256          &16         &256          &64             &10$\%$         &\(3\times 3\)   &3           \\
          BIN512          &16         &512          &64             &10$\%$         &\(3\times 3\)   &3           \\
          BIN2048         &16         &2048         &64             &10$\%$         &\(3\times 3\)   &3           \\
          \hline
          L4              &4          &1024         &64             &10$\%$         &\(3\times 3\)   &3           \\
          L8              &8          &1024         &64             &10$\%$         &\(3\times 3\)   &3           \\
          L32             &32         &1024         &64             &10$\%$         &\(3\times 3\)   &3           \\
          \hline
          D32             &16         &1024         &32             &10$\%$         &\(3\times 3\)   &3           \\
          D128            &16         &1024         &128            &10$\%$         &\(3\times 3\)   &3           \\
          \hline
          S5              &16         &1024         &64             &10$\%$         &\(5\times 5\)   &3           \\
          S7              &16         &1024         &64             &10$\%$         &\(7\times 7\)   &3           \\
          \hline
          T2              &16         &1024         &64             &10$\%$         &\(3\times 3\)   &2           \\
          T5              &16         &1024         &64             &10$\%$         &\(3\times 3\)   &5           \\
          \hline
          PD$\_$few       &16         &1024         &64             &256 per 8-day  &\(3\times 3\)   &3           \\
          PD$\_$0.3       &16         &1024         &64             &30$\%$         &\(3\times 3\)   &3           \\
          PD$\_$Reg       &16         &1024         &64             &North hem.     &\(3\times 3\)   &3           \\
          \hline
          NO$\_$Pre       &16         &1024         &64             &NO              &\(3\times 3\)   &3           \\
          NO$\_$Bin       &16         &NO           &64             &10$\%$          &\(3\times 3\)   &3           \\
          \bottomrule
        \end{tabular}
      \end{sc}
    \end{small}
  \end{center}
\end{table}

\section{Experiment}
\label{appendix_experiment_details}
Model optimization uses Adam optimizer with parameters \(\beta_1=0.95\) and \(\beta_2=0.99\) \cite{Loshchilov2019}. The learning rate follows a cosine decay schedule with a base rate of \(1\times10^{-4}\) and a 10-epoch warm-up \cite{Loshchilov2017}. Weight decay is set at 0.05, and the batch size is set at 256, determined by GPU memory constraints. The model is trained for 100 iterations, ensuring that each pretraining data point is statistically seen at least once. In each iteration, data from different years are randomly distributed across GPUs, each of which processes the 46 8-day averages. In total, the model is exposed to over 1.8 billion image cubes during training.

We did a simple experiment to select the optimal base rate (\(1\times 10^{-4}\)) from four candidates \([2.5\times10^{-5}, 5\times10^{-5}, 1\times10^{-4}, 5\times10^{-4}]\), using the prediction accuracy of air-sea O$_2$ flux by the corresponding fine-tuning model. The optimal base rate is applied to all the other models, unless specified otherwise.

To alleviate the computational overhead associated with repeatedly loading large satellite imagery files, in each data loading step (i.e., iteration), 100 batches of 256 records are randomly drawn, ensuring diversity across both spatial and temporal domains. This approximate sampling strategy improves statistical representativeness, stabilizes gradient updates, and substantially reduces I/O latency. Model pretraining was conducted on 16 NVIDIA RTX 4090 GPUs for approximately 2-7 days dependent on model variants.

We fine-tune separate models for each task by adding a linear output layer on top of the pretrained encoder. The input to this layer is the concatenation of the [CLS] token (see \citet{He2022,Devlin2019}) and the center pixels of the SST and Chl sub-cubes. The centers of SST and Chl are selected because of their spatiotemporal linkage to the downstream targets. The embedding vector for each discretized bin is fixed (not updated) during the fine-tuning step. Fine-tuning uses a cosine learning rate decay, with a base learning rate of \(1 \times 10^{-4}\) and a 10-epoch warm-up. The batch size is set at 256, and epoch is set at 100 for all the downstream tasks. The weight decay is set to 0.01 for all downstream tasks. Early stopping with a patience of 10 epochs is applied during fine-tuning.

The uncertainty for prediction is quantified as one standard deviation of the prediction accuracies. For each OcMAE model variant, we perform 11 independent fine-tuning runs. From each run, we extract the prediction accuracy at the epoch with the optimal validation performance, along with the accuracies from the immediately preceding and subsequent epochs to account for local variability. This results in a total of 33 prediction accuracy values for the testing dataset per downstream task for each model. For the baselines without fine-tuning, the prediction accuracy values are obtained by training models on 33 bootstrap resamples of the training dataset. With over 30 samples, the sampling distribution of the mean is approximately Gaussian by the Central Limit Theorem, justifying the use of the sample mean and standard deviation to summarize performance and uncertainty.

\section{Setup for the Other Models}
\label{appendix_experiment_details_other_models}
We benchmark our model against LR, RF, XGB, MLP, and TabPFN. Among these models, LR and MLP cannot intrinsically handle missing values. In our experiments, we used the mean of the image cube to fill the missing values of corresponding features for these algorithms. For the other algorithms, we did not fill the missing values. Since LR and tree-based models are insensitive to the scale of the training data, we use the original data as the input. For the MLP and TabPFN, we standardize (z-normalization) the input and output variables. TabPFN cannot consume all the training data for the \(p\)CO$_2$ task (over 2,000,000 data points). We sampled every 20 data points to approximate the distribution of the training data and ran the test for every 10,000 data points, which were concatenated to get the prediction of the testing data. 

We used default parameters for LR and TabPFN. For tree-based models and MLP, we searched for the optimal hyperparameters through grid-search technique. The optimal hyperparameters for the tree-based models are shown in Table~\ref{tab-hyperparameter-tree-model}. The optimal hyperparameters for the MLP are shown in Table~\ref{tab-hyperparameter-ffnn}. Due to computational constraints, we could not search for a large hyperparameter space. The prediction accuracy may be improved by searching for better hyperparameters for these algorithms.

\begin{table}[t]
  \caption{Hyper-parameters for random forests (RF) and extreme gradient boost (XGB). Each value in the list of number of estimates are used for surface-ocean \(p\)CO$_2$, surface-ocean O$_2$ concentration, air-sea O$_2$ flux, oceanic NCP over the mixed layer, oceanic GPP integrated over the euphotic zone, oceanic CR integrated over the euphotic zone, and marine N$_2$ fixation rate, respectively. The numbers of estimates for NPP and nitrification are 100. }
  \label{tab-hyperparameter-tree-model}
  \begin{center}
    \begin{small}
      \begin{sc}
        \begin{tabular}{lccr}
          \toprule
          Hyper-parameter               & RF                                   & XGB\\
          \midrule
          Estimates                     & [1000, 200, 200, 100, 100, 100, 50]  & [1000, 200, 200, 100, 100, 100, 50]\\
          learning rate                 & None                                 & 0.1\\
          Maximum depth                 & 90                                   & 6\\
          \(L_2\)-regularization        & None                                 & 10\\
          min\(\_\)samples\(\_\)split   & max(\(0.1\%\) training data, 2)      & None\\
          max\(\_\)features             & 0.5                                  & All\\  
          \bottomrule
        \end{tabular}
      \end{sc}
    \end{small}
  \end{center}
  \vskip -0.1in
\end{table}

\begin{table}[t]
  \caption{Hyper-parameters for multi-layer perceptron (MLP). Hidden layers and dimension for NPP and nitrification are 2 and 16. }
  \label{tab-hyperparameter-ffnn}
  \begin{center}
    \begin{small}
      \begin{sc}
        \begin{tabular}{lcccccccr}
          \toprule
          Hyper-parameter     & \(p\)CO$_2$& O$_2$      & O$_2$ flux  & NCP        & GPP      & CR      & N$_2$ fix\\
          \midrule
          hidden layers       & 8          & 12         & 8           & 4          & 1        & 2       & 1\\
          hidden dimension    & 64         & 64         & 64          & 32         & 16       & 16      & 16\\
          batch               & 512        & 512        & 512         & 512        & 512      & 512     & 512\\
          learning rate       & 0.0001     & 0.0001     & 0.0001      & 0.0001     & 0.0001   & 0.0001  & 0.0001\\
          weight decay        & 0.05       & 0.05       & 0.05        & 0.05       & 0.05     & 0.05    & 0.05\\
          \bottomrule
        \end{tabular}
      \end{sc}
    \end{small}
  \end{center}
  \vskip -0.1in
\end{table}

\section{Tracer Transport Equation}
\label{appendix-tracer-transport}
We consider the horizontal two-dimensional tracer transport equation, which describes spatiotemporal evolution of surface ocean properties inferred from satellite remote sensing observations. For an incompressible fluid (e.g., the ocean), the discrete form of the equation is written as follows:
\begin{equation}
\label{equation-ad-discrete}
C_{i,j}^{n+1}
=
C_{i,j}^{n}
- \Delta t \, A_{i,j}^{n}
+ \Delta t \, D_{i,j}^{n}
+ \Delta t \, S_{i,j}^{n},
\end{equation}
where \(C_{i,j}^{n}\) is the tracer concentration, which in this study can represent biomass concentration (biological state) or temperature (physical state). \(A_{i,j}^n\), \(D_{i,j}^n\), and \(S_{i,j}^n\) represent the advection, diffusion, and source-sink terms, respectively. The indices \(i\), \(j\), and \(n\) corresponds to the \(x\) axis (east–west direction; positive eastward), \(y\) axis (north-south direction; positive northward), and the discrete time step, respectively, and \(\Delta t\) is the time increment between two adjacent time steps. 

The horizontal advection term \(A_{i,j}^n\) in Equation (\ref{equation-ad-discrete}) can be expressed as:
\begin{equation}
\label{equation-ad-discrete-advection}
A_{i,j}^{n}
=
\left(u \frac{\partial C}{\partial x}\right)_{i,j}^n
+
\left(v \frac{\partial C}{\partial y}\right)_{i,j}^n,
\end{equation}
where the two terms on the right-hand side of Equation (\ref{equation-ad-discrete-advection}) can be written as follows:
\begin{equation}
\label{equation-ad-discrete-advection-neighbor-x-1}
\left(u \frac{\partial C}{\partial x}\right)_{i,j}^n
=
u_{i,j}^{n}\frac{C_{i+1,j}^{n}-C_{i-1,j}^{n}}{2\Delta x},
\end{equation}
\begin{equation}
\label{equation-ad-discrete-advection-neighbor-y-1}
\left(v \frac{\partial C}{\partial y}\right)_{i,j}^n
=
v_{i,j}^{n}\frac{C_{i,j+1}^{n}-C_{i,j-1}^{n}}{2\Delta y}.
\end{equation}
Equations (\ref{equation-ad-discrete-advection-neighbor-x-1}-\ref{equation-ad-discrete-advection-neighbor-y-1}) also can be calculated as the difference between adjacent grids as follows:
\begin{equation}
\label{equation-ad-discrete-advection-neighbor-x-2}
\left(u \frac{\partial C}{\partial x}\right)_{i,j}^n
=
\begin{cases}
u_{i,j}^{n}
\frac{C_{i,j}^{n}-C_{i-1,j}^{n}}{\Delta x}, & u_{i,j}^{n} > 0, \\
u_{i,j}^{n}
\frac{C_{i+1,j}^{n}-C_{i,j}^{n}}{\Delta x}, & u_{i,j}^{n} < 0,
\end{cases}
\end{equation}

\begin{equation}
\label{equation-ad-discrete-advection-neighbor-y-2}
\left(v \frac{\partial C}{\partial y}\right)_{i,j}^n
=
\begin{cases}
v_{i,j}^{n}
\frac{C_{i,j}^{n}-C_{i,j-1}^{n}}{\Delta x}, & v_{i,j}^{n} > 0, \\
v_{i,j}^{n}
\frac{C_{i,j+1}^{n}-C_{i,j}^{n}}{\Delta x}, & v_{i,j}^{n} < 0.
\end{cases}
\end{equation}
where horizontal velocities \(u_{i,j}^{n}\) and \(v_{i,j}^{n}\) are positive toward the east and north, respectively.

The diffusion term \(D_{i,j}^{n+1}\) in Equation (\ref{equation-ad-discrete}) can be written as:
\begin{equation}
\label{equation-ad-discrete-diffusion}
D_{i,j}^{n+1}
=
\left(
K_x
\frac{C_{i+1,j}^{\,n} - 2C_{i,j}^{\,n} + C_{i-1,j}^{\,n}}{\Delta x^2}
+
K_y
\frac{C_{i,j+1}^{\,n} - 2C_{i,j}^{\,n} + C_{i,j-1}^{\,n}}{\Delta y^2}
\right),
\end{equation}
where \(K_x\) and \(K_y\) represent the diffusion coefficients in the longitudinal and latitudinal directions, respectively.

The source-sink term \(S_{i,j}^{n}\) in Equation (\ref{equation-ad-discrete}) varies with tracer. To derive a general model, we assume that the source-sink term \(S_{i,j}^{n}\) has the following form:
\begin{equation}
\label{equation-ad-discrete-sms-general}
    S_{i,j}^{n}=f(Q_{i,j}^{1,n},Q_{i,j}^{2,n},...,Q_{i,j}^{p,n}),
\end{equation}
where \(Q_{i,j}^{.,n}\) represents factors that regulate \(S_{i,j}^{n}\) and \(p\) represents the number of controlling factors. Equation (\ref{equation-ad-discrete-sms-general}) can be decomposed with respect to time based on controlling factors as follows:
\begin{equation}
\label{equation-ad-discrete-sms-general-diff}
\Delta S_{i,j}^{n}
=
\sum_{k=1}^{p}\Delta Q_{i,j}^{k,n}\frac{\partial S_{i,j}^{n}}{\partial Q_{i,j}^{k,.}}\Biggr\rvert_{Q_{i,j}^{k,.}=Q_{i,j}^{k,n}},
\end{equation}
where \(\Delta S_{i,j}^{n}\) and \(\Delta Q_{i,j}^{k,n}\) are defined as temporal difference as follows:
\begin{equation}
\Delta S_{i,j}^{n}=S_{i,j}^{n+1}-S_{i,j}^{n},
\end{equation}
\begin{equation}
\Delta Q_{i,j}^{k,n}=Q_{i,j}^{k,n+1}-Q_{i,j}^{k,n}.
\end{equation}

Substituting Equations (\ref{equation-ad-discrete-advection}-\ref{equation-ad-discrete-sms-general-diff}) into Equation (\ref{equation-ad-discrete}) gives the following equation:
\begin{equation}
\label{equation-ad-discrete-all-terms}
\begin{split}
C_{i,j}^{n+1} - C_{i,j}^{n}
&+ \Delta t
\left(
u_{i,j}^{n}\frac{C_{i+1,j}^{n}-C_{i-1,j}^{n}}{2\Delta x}
+ v_{i,j}^{n}\frac{C_{i,j+1}^{n}-C_{i,j-1}^{n}}{2\Delta y}
\right) \\
&- \Delta t
\left(
K_x
\frac{C_{i+1,j}^{\,n} - 2C_{i,j}^{\,n} + C_{i-1,j}^{\,n}}{\Delta x^2}
+ K_y
\frac{C_{i,j+1}^{\,n} - 2C_{i,j}^{\,n} + C_{i,j-1}^{\,n}}{\Delta y^2}
\right) \\
&- \Delta t
\left(
S_{i,j}^{n}+
\sum_{k=1}^{p}\Delta Q_{i,j}^{k,n}\frac{\partial S_{i,j}^{n}}{\partial Q_{i,j}^{k,.}}\Biggr\rvert_{Q_{i,j}^{k,.}=Q_{i,j}^{k,n}}
\right)
= 0 .
\end{split}
\end{equation}
Equation (\ref{equation-ad-discrete-all-terms}) can be expressed as follows after some mathematical reorganizations:
\begin{equation}
\label{equation-ad-discrete-all-terms-reorg}
\begin{split}
C_{i,j}^{n+1} 
&+ 
\left(
-1+\frac{2\Delta t K_x}{\Delta x^2} + \frac{2\Delta t K_y}{\Delta y^2}
\right)C_{i,j}^{n}\\
&+ \Delta t
\left(
\frac{u_{i,j}^{n}}{2\Delta x}
-\frac{K_x}{\Delta x^2}
\right)C_{i+1,j}^{n} \\
&+ \Delta t
\left(
-\frac{u_{i,j}^{n}}{2\Delta x}
-\frac{K_x}{\Delta x^2}
\right)C_{i-1,j}^{n} \\
&+ \Delta t
\left(
\frac{v_{i,j}^{n}}{2\Delta y}
-\frac{K_y}{\Delta y^2}
\right)C_{i,j+1}^{n} \\
&+ \Delta t
\left(
-\frac{v_{i,j}^{n}}{2\Delta y}
-\frac{K_y}{\Delta y^2}
\right)C_{i,j-1}^{n} \\
&- \Delta t
\sum_{k=1}^{p} Q_{i,j}^{k,n+1}
\frac{\partial S_{i,j}^{n}}{\partial Q_{i,j}^{k,.}}\Biggr\rvert_{Q_{i,j}^{k,.}=Q_{i,j}^{k,n}}
\\
&+ \Delta t
\sum_{k=1}^{p} Q_{i,j}^{k,n}
\frac{\partial S_{i,j}^{n}}{\partial Q_{i,j}^{k,.}}\Biggr\rvert_{Q_{i,j}^{k,.}=Q_{i,j}^{k,n}}
\\
&- \Delta t
S_{i,j}^{n}
= 0.
\end{split}
\end{equation}

Equation (\ref{equation-ad-discrete-all-terms-reorg}) suggests that the model pretrained on input \(\left[C_{i,j}^{n+1}, C_{i,j}^{n}, C_{i+1,j}^{n}, C_{i-1,j}^{n}, C_{i,j+1}^{n}, C_{i,j-1}^{n}, Q_{i,j}^{k,n+1},Q_{i,j}^{k,n}\right]\) learns equation coefficients. The spatially adjacent grids constrain the advection and diffusion processes, while temporal masking and reconstruction of controlling factors enable the model to learn the sensitivity of source–sink term to their temporal variability. Equations (\ref{equation-ad-discrete-all-terms} and \ref{equation-ad-discrete-all-terms-reorg}) can also be derived using Equations (\ref{equation-ad-discrete-advection-neighbor-x-2} and \ref{equation-ad-discrete-advection-neighbor-y-2}), leading to a slightly different equation that is not shown here. 

In marine biogeochemistry, tracers can be classified into physical and biological components. Key biological components include nutrient concentration (e.g., nitrate), phytoplankton biomass concentration, detritus, and zooplankton biomass concentration. Key physical components include temperature. Among these variables, satellite observations can be used to derive sea surface temperature (SST) and chlorophyll concentration (Chl) which is commonly used as a proxy of phytoplankton biomass concentration. Usually, Chl and SST are sufficient to capture key variability in most of the oceanic biogeochemical processes. Here, we derive the source-sink term of Chl as an example. Similar approach can be used to develop the source-sink term for SST, which will not be shown here.

The source-sink term \(S_{i,j}^{n}\) for Chl is influenced by factors including phytoplankton growth through photosynthesis (i.e., gross primary production, GPP), grazing by zooplankton, phytoplankton modality, and sinking out of the surface ocean due to gravitation. Downstream tasks GPP, NCP, and CR are encapsulated in these processes. Primary productivity at the surface ocean includes GPP, net primary production NPP=GPP-AR where AR represent autotrophic respiration due to phytoplankton, and net community production NCP=GPP-CR where CR denotes community respiration due to both phytoplankton and bacteria. Primary productivity is influenced by factors including Chl, light availability, SST, and nutrient availability. Based on data availability, we assume that the \(S_{i,j}^{n}\) term is a function of Chl, light availability, nutrient concentration, and SST:
\begin{equation}
\label{equation-ad-discrete-sms-chl}
    S_{i,j}^{n}=f(C_{i,j}^{n},I_{i,j}^{n},T_{i,j}^{n},N_{i,j}^{n}),
\end{equation}
where \(I_{i,j}^{n}\), \(T_{i,j}^{n}\), and \(N_{i,j}^{n}\) represent photosynthetically active radiation (PAR), SST, and nutrient concentration, respectively. \(S_{i,j}\) can be further decomposed as follows:
\begin{equation}
\label{equation-ad-discrete-sms-chl-diff}
\Delta S_{i,j}^{n}
=
\frac{\partial S_{i,j}^{n}}{\partial C_{i,j}^{.}}\Biggr\rvert_{C_{i,j}^{.}=C_{i,j}^{n}}\Delta C_{i,j}^{n}
+
\frac{\partial S_{i,j}^{n}}{\partial I_{i,j}^{.}}\Biggr\rvert_{I_{i,j}^{.}=I_{i,j}^{n}}\Delta I_{i,j}^{n}
+
\frac{\partial S_{i,j}^{n}}{\partial T_{i,j}^{.}}\Biggr\rvert_{T_{i,j}^{.}=T_{i,j}^{n}}\Delta T_{i,j}^{n}
+
\frac{\partial S_{i,j}^{n}}{\partial N_{i,j}^{.}}\Biggr\rvert_{N_{i,j}^{.}=N_{i,j}^{n}}\Delta N_{i,j}^{n},
\end{equation}
where \(\Delta S_{i,j}^{n}\), \(\Delta C_{i,j}^{n}\), \(\Delta I_{i,j}^{n}\), \(\Delta T_{i,j}^{n}\), and \(\Delta N_{i,j}^{n}\) represent temporal changes in source-sink term, tracer concentration, light, temperature, and nutrient concentration, respectively: 
\begin{equation}
\Delta C_{i,j}^{n}=C_{i,j}^{n+1}-C_{i,j}^{n},
\end{equation}
\begin{equation}
\Delta I_{i,j}^{n}=I_{i,j}^{n+1}-I_{i,j}^{n},
\end{equation}
\begin{equation}
\Delta T_{i,j}^{n}=T_{i,j}^{n+1}-T_{i,j}^{n},
\end{equation}
\begin{equation}
\label{equation-ad-discrete-N-temporal-change}
\Delta N_{i,j}^{n}=N_{i,j}^{n+1}-N_{i,j}^{n}.
\end{equation}

Substituting Equations (\ref{equation-ad-discrete-sms-chl}-\ref{equation-ad-discrete-N-temporal-change}) into Equation (\ref{equation-ad-discrete-all-terms-reorg}) gives:
\begin{equation}
\label{equation-ad-discrete-all-terms-reorg-chl}
\begin{split}
\left(
1 
- \Delta t
\frac{\partial S_{i,j}^{n}}{\partial C_{i,j}^{.}}\Biggr\rvert_{C_{i,j}^{.}=C_{i,j}^{n}}
\right) C_{i,j}^{n+1} 
&+ 
\left(
-1
+\frac{2\Delta t K_x}{\Delta x^2} 
+ \frac{2\Delta t K_y}{\Delta y^2}
+\Delta t
\frac{\partial S_{i,j}^{n}}{\partial C_{i,j}^{.}}\Biggr\rvert_{C_{i,j}^{.}=C_{i,j}^{n}}
\right)C_{i,j}^{n}\\
&+ \Delta t
\left(
\frac{u_{i,j}^{n}}{2\Delta x}
-\frac{K_x}{\Delta x^2}
\right)C_{i+1,j}^{n} \\
&+ \Delta t
\left(
-\frac{u_{i,j}^{n}}{2\Delta x}
-\frac{K_x}{\Delta x^2}
\right)C_{i-1,j}^{n} \\
&+ \Delta t
\left(
\frac{v_{i,j}^{n}}{2\Delta y}
-\frac{K_y}{\Delta y^2}
\right)C_{i,j+1}^{n} \\
&+ \Delta t
\left(
-\frac{v_{i,j}^{n}}{2\Delta y}
-\frac{K_y}{\Delta y^2}
\right)C_{i,j-1}^{n} \\
&- \Delta t
\frac{\partial S_{i,j}^{n}}{\partial I_{i,j}^{.}}\Biggr\rvert_{I_{i,j}^{.}=I_{i,j}^{n}}
I_{i,j}^{n+1} \\
&+ \Delta t
\frac{\partial S_{i,j}^{n}}{\partial I_{i,j}^{.}}\Biggr\rvert_{I_{i,j}^{.}=I_{i,j}^{n}}
I_{i,j}^{n} \\
&- \Delta t
\frac{\partial S_{i,j}^{n}}{\partial T_{i,j}^{.}}\Biggr\rvert_{T_{i,j}^{.}=T_{i,j}^{n}}
T_{i,j}^{n+1} \\
&+ \Delta t
\frac{\partial S_{i,j}^{n}}{\partial T_{i,j}^{.}}\Biggr\rvert_{T_{i,j}^{.}=T_{i,j}^{n}}
T_{i,j}^{n} \\
&- \Delta t
\frac{\partial S_{i,j}^{n}}{\partial N_{i,j}^{.}}\Biggr\rvert_{N_{i,j}^{.}=N_{i,j}^{n}}
N_{i,j}^{n+1} \\
&+ \Delta t
\frac{\partial S_{i,j}^{n}}{\partial N_{i,j}^{.}}\Biggr\rvert_{N_{i,j}^{.}=N_{i,j}^{n}}
N_{i,j}^{n} \\
&- \Delta t
S_{i,j}^{n}
= 0.
\end{split}
\end{equation}

Equation (\ref{equation-ad-discrete-all-terms-reorg-chl}) can be generalized to a grid or image (e.g., \(3\times 3\)):
\begin{equation}
\label{equation-ad-discrete-all-terms-reorg-chl-matrix}
\mathbf{A}^{n+1}\mathbf{C}^{n+1}
+\mathbf{A}^{n}\mathbf{C}^{n}
-\mathbf{B}_I^{n}\mathbf{I}^{n+1}
+\mathbf{B}_I^{n}\mathbf{I}^{n}
-\mathbf{B}_T^{n}\mathbf{T}^{n+1}
+\mathbf{B}_T^{n}\mathbf{T}^{n}
-\mathbf{B}_N^{n}\mathbf{N}^{n+1}
+\mathbf{B}_N^{n}\mathbf{N}^{n}
+\mathbf{S}^{n}=0,
\end{equation}
where \(\mathbf{C}^{n}\) and \(\mathbf{C}^{n+1}\) are column vectors that represent \(3\times 3\) grids (images) of the tracer concentration fields at the time steps of \(n\) and \(n+1\), respectively:
\begin{equation}
\mathbf{C}^{n}
=
\left[
C_{i-1,j-1}^{n},
C_{i-1,j}^{n},
C_{i-1,j+1}^{n},
C_{i,j-1}^{n},
C_{i,j}^{n},
C_{i,j+1}^{n},
C_{i+1,j-1}^{n},
C_{i+1,j}^{n},
C_{i+1,j+1}^{n}
\right]^\top,
\end{equation}

\begin{equation}
\mathbf{C}^{n+1}
=
\left[
C_{i-1,j-1}^{n+1},\ldots,C_{i+1,j+1}^{n+1}
\right]^\top .
\end{equation}

and \(\mathbf{I}^{n}\), \(\mathbf{T}^{n}\), and \(\mathbf{N}^{n}\) are column vectors that represent \(3\times 3\) grids of forcing fields at the time step \(n\):

\begin{equation}
\mathbf{X}^{n} =
\begin{bmatrix}
X_{i-1,j-1}^{n} &
X_{i-1,j}^{n} &
X_{i-1,j+1}^{n} &
X_{i,j-1}^{n} &
X_{i,j}^{n} &
X_{i,j+1}^{n} &
X_{i+1,j-1}^{n} &
X_{i+1,j}^{n} &
X_{i+1,j+1}^{n}
\end{bmatrix}^{\top},
\end{equation}
where \(\quad \mathbf{X}\in\{\mathbf{I},\mathbf{T},\mathbf{N}\}\). \(\mathbf{S}^{n}\) is a column vectors defined as follows:
\begin{equation}
\mathbf{S}^{n}
=
-\Delta t\left[
S_{i-1,j-1}^{n},
S_{i-1,j}^{n},
S_{i-1,j+1}^{n},
S_{i,j-1}^{n},
S_{i,j}^{n},
S_{i,j+1}^{n},
S_{i+1,j-1}^{n},
S_{i+1,j}^{n},
S_{i+1,j+1}^{n}
\right]^\top,
\end{equation}

\(\mathbf{A}^{n}\), \(\mathbf{A}^{n+1}\), \(\mathbf{B}_I^n\), \(\mathbf{B}_T^n\), and \(\mathbf{B}_N^n\) in Equation (\ref{equation-ad-discrete-all-terms-reorg-chl-matrix}) are matrices defined below. \(\mathbf{A}^{n}\) represents advection and diffusion processes:
\begin{equation}
\label{matrix-A-n}
\mathbf{A}^{n} =
\begin{bmatrix}
b_c^{i-1,j-1} & b_E^{i-1,j-1} & 0 & b_N^{i-1,j-1} & 0 & 0 & 0 & 0 & 0 \\
b_W^{i,j-1} & b_c^{i,j-1} & b_E^{i,j-1} & 0 & b_N^{i,j-1} & 0 & 0 & 0 & 0 \\
0 & b_W^{i+1,j-1} & b_c^{i+1,j-1} & 0 & 0 & b_N^{i+1,j-1} & 0 & 0 & 0 \\
b_S^{i-1,j} & 0 & 0 & b_c^{i-1,j} & b_E^{i-1,j} & 0 & b_N^{i-1,j} & 0 & 0 \\
0 & b_S^{i,j} & 0 & b_W^{i,j} & b_c^{i,j} & b_E^{i,j} & 0 & b_N^{i,j} & 0 \\
0 & 0 & b_S^{i+1,j} & 0 & b_W^{i+1,j} & b_c^{i+1,j} & 0 & 0 & b_N^{i+1,j} \\
0 & 0 & 0 & b_S^{i-1,j+1} & 0 & 0 & b_c^{i-1,j+1} & b_E^{i-1,j+1} & 0 \\
0 & 0 & 0 & 0 & b_S^{i,j+1} & 0 & b_W^{i,j+1} & b_c^{i,j+1} & b_E^{i,j+1} \\
0 & 0 & 0 & 0 & 0 & b_S^{i+1,j+1} & 0 & b_W^{i+1,j+1} & b_c^{i+1,j+1}
\end{bmatrix},
\end{equation}
where the entries in the matrix are defined as:
\begin{align}
b_c^{p,q} &=
-1
+\frac{2\Delta t K_x}{\Delta x^2}
+\frac{2\Delta t K_y}{\Delta y^2}
+\Delta t
\frac{\partial S_{p,q}^{n}}{\partial C_{p,q}^{.}}\Bigr\rvert_{C_{p,q}^{.} = C_{p,q}^{n}}, \\
b_E^{p,q} &=
\Delta t
\left(
\frac{u_{p,q}^{n}}{2\Delta x}
-\frac{K_x}{\Delta x^2}
\right), \\
b_W^{p,q} &=
\Delta t
\left(
-\frac{u_{p,q}^{n}}{2\Delta x}
-\frac{K_x}{\Delta x^2}
\right), \\
b_N^{p,q} &=
\Delta t
\left(
\frac{v_{p,q}^{n}}{2\Delta y}
-\frac{K_y}{\Delta y^2}
\right), \\
b_S^{p,q} &=
\Delta t
\left(
-\frac{v_{p,q}^{n}}{2\Delta y}
-\frac{K_y}{\Delta y^2}
\right).
\end{align}

\(\mathbf{A}^{n+1}\) represents the sensitivity of the source-sink term to the the tracer:
\begin{equation}
\mathbf{A}^{n+1}=
\mathbf{I}
-
\Delta t
\begin{bmatrix}
  a_{i-1,j-1}^{n} &0 &0 &0 &0 &0 &0 &0 &0\\
  0 &a_{i-1,j}^{n} &0 &0 &0 &0 &0 &0 &0\\
  0 &0 &a_{i-1,j+1}^{n} &0 &0 &0 &0 &0 &0\\
  0 &0 &0 &a_{i,j-1}^{n} &0 &0 &0 &0 &0\\
  0 &0 &0 &0 &a_{i,j}^{n} &0 &0 &0 &0\\
  0 &0 &0 &0 &0 &a_{i,j+1}^{n} &0 &0 &0\\
  0 &0 &0 &0 &0 &0 &a_{i+1,j-1}^{n} &0 &0\\ 
  0 &0 &0 &0 &0 &0 &0 &a_{i+1,j}^{n} &0\\
  0 &0 &0 &0 &0 &0 &0 &0 &a_{i+1,j+1}^{n}
\end{bmatrix},
\end{equation}
where \(a_{p,q}^{n}=\frac{\partial S_{p,q}^{n}}{\partial C_{p,q}^{.}}\Bigr\rvert_{C_{p,q}^{.}=C_{p,q}^{n}}\).

\(\mathbf{B}_I^n\), \(\mathbf{B}_T^n\), and \(\mathbf{B}_N^n\), represent the sensitivity of the source-sink term to the forcing factors defined as follows:
\begin{equation}
\mathbf{B}_{F}^{n}=
\Delta t
\begin{bmatrix}
d_{i-1,j-1}^{F,n} &0 &0 &0 &0 &0 &0 &0 &0\\
0 &d_{i-1,j}^{F,n} &0 &0 &0 &0 &0 &0 &0\\
0 &0 &d_{i-1,j+1}^{F,n} &0 &0 &0 &0 &0 &0\\
0 &0 &0 &d_{i,j-1}^{F,n} &0 &0 &0 &0 &0\\
0 &0 &0 &0 &d_{i,j}^{F,n} &0 &0 &0 &0\\
0 &0 &0 &0 &0 &d_{i,j+1}^{F,n} &0 &0 &0\\
0 &0 &0 &0 &0 &0 &d_{i+1,j-1}^{F,n} &0 &0\\
0 &0 &0 &0 &0 &0 &0 &d_{i+1,j}^{F,n} &0\\
0 &0 &0 &0 &0 &0 &0 &0 &d_{i+1,j+1}^{F,n}\\
\end{bmatrix},
\end{equation}
where \(d_{p,q}^{F,n}=\frac{\partial S_{p,q}^{n}}{\partial F_{p,q}^{.}}\Bigr\rvert_{F_{p,q}^{.}=F_{p,q}^{n}}\) and \(F\) can be light (\(I\)), temperature (\(T\)), and nutrient (\(N\)).

Given input data \(\mathbf{C^n}\), \(\mathbf{I^n}\), \(\mathbf{T^n}\), and \(\mathbf{N^n}\), reconstructing a randomly masked subset of values in the spatiotemporal field of Chl and the associated controlling factors from their visible values enables the model to learn the following processes:
\begin{itemize}
    \item \textbf{Physical processes:} reconstructing masked Chl from spatial neighboring visible values allows the model to learn the contribution of advection and diffusion processes to the local change of Chl (i.e., matrix \(\mathbf{A^{n}}\)), as a result capturing the spatial pattern of the Chl field. Importantly, \(\mathbf{A^{n}}\) also shows the boundary effect for pixels at the boundaries.
    \item \textbf{Source-sink processes:} learning the pattern of source-sink processes from its temporal change with respect to the associated controlling factors, such as tracer concentration and other environmental variables (e.g., nutrient, light, and temperature). The model acquires these knowledge through learning the matrices of \(\mathbf{A}^{n+1}\), \(\mathbf{B}_{I}^{n}\), \(\mathbf{B}_{T}^{n}\), and \(\mathbf{B}_{N}^{n}\).
\end{itemize}

For the tracer of SST, advection and diffusion processes, i.e. Equations (\ref{equation-ad-discrete}-\ref{equation-ad-discrete-diffusion}), remain the same. Its source-sink term is primarily driven by air-sea heat flux and mixed layer dynamics, which is closely linked to the physical controls on the O$_2$ at the surface ocean, one of our downstream tasks. Taken together, algorithm design is guided by the following considerations:
\begin{itemize}
    \item \textbf{Operator learning}. The tracer transport equation suggests that the model learns an operator representing the underlying data-generating processes. The mathematical foundation of this approach is supported by the universal approximation \citep{Lu2021}. Additionally, transformers do not introduce inductive bias into adjacent grids, as a result allowing \(\Delta x\) to vary with latitudes. This variation can be captured by geographical location, which is represented as a single value for each image cube and added to individual pixels. Other region-dependent factors, which are not captured by the other input variables, may also be encoded by the geographical location and seasonality (the day of year).
    
    \item \textbf{Collinearity}. Equations (\ref{equation-ad-discrete-all-terms-reorg} and \ref{equation-ad-discrete-all-terms-reorg-chl}) indicate that spatiotemporal correlations in the input variables can hinder the model from learning efficient data representations due to collinearity. A high masking rate, which acts similarly to feature selection, can reduce such correlation and facilitate model training. This observation is consistent with previous studies showing that higher masking rates can lead to more robust representations in image and video datasets \citep{He2022,Feichtenhofer2022}.
    
    \item \textbf{Spatial and temporal scales}. The spatial and temporal scales of the input variables are closely linked to their degree of collinearity. In this study, satellite remote sensing datasets have been resampled to a spatial resolution of \(0.083^{\circ}\times0.083^{\circ}\) and a temporal resolution of 8-day averages. In some regions, particularly subtropical area, the input variables are highly correlated at these spatiotemporal scales. Therefore, a high masking rate helps the model learn robust spatiotemporal representations of the underlying data generating processes.
    
    \item \textbf{Downstream tasks}. Model performance on downstream tasks depends on factors such as nonlinearity and their relevance to the pretraining datasets. \textbf{First}, dissolved O$_2$ at the surface ocean is largely controlled by solubility, which is well described by temperature. Because temperature is included in the pretraining data, this type of downstream tasks is expected to be well predicted by the model. \textbf{Second}, for downstream tasks associated with components of the source-sink term, prediction accuracy is expected to improve as pretraining implicitly guilds the model to learn the physical processes from the input variables, acting as prior from a Bayesian perspective. At the same time, fine-tuning dataset is critical for isolating the relevant processes within the source-sink term. \textbf{Third}, for downstream tasks whose dependent variables (or some) are not included in the input variables, the system is analogous to a dynamical system with missing states, making predictions more depend on initial states \citep{Brajard2020,Cheng2023}. This is consistent with the downstream tasks of GPP and N$_2$ fixation rate, which depend on additional input variables such as iron concentration. Consequently, the model performs poorly on these tasks when the number of labeled samples is limited.
\end{itemize}

Finally, the influence of nutrient concentration on the oceanic biogeochemical process (e.g., GPP and NPP) varies across the world's oceans. For example, the ecosystem in the subtropical regions is typically limited by the availability of nitrate, while the ecosystem in the Southern Ocean is commonly limited by iron. In addition, there are sparse nutrient concentration measurements. Although there are many different nutrient data simulated by numerical models, we prefer to use wind speed and mixed layer depth data as a proxy of nutrient availability, which is based on the assumption that nutrient is supplied from beneath through mixed layer depth variation driven by wind speed.

\section{Model Performance on GPP, NPP, nitrification, and N$_2$ Fixation Tasks}
\label{appendix-gpp-n2fix}
Model variants and baseline models performance on the GPP and N$_2$ fixation tasks are shown in Table~\ref{appendix-tab-pred-gpp-n2fix}. Negative values in some predictions mean that model predictions are worse than average.

\begin{table}[t]
  \caption{The prediction accuracies (\(R^2\)) of GPP, NPP, nitrification, and N$_2$ fixation rate (N$_2$FIX) derived by different model variants. Model configuration is provided in Table~\ref{appendix-table-model-variants}. The uncertainties are quantified as one standard deviation (see Appendix \ref{appendix_experiment_details}).}
  \label{appendix-tab-pred-gpp-n2fix}
  \begin{center}
    \begin{small}
      \begin{sc}
        \begin{tabular}{lccccccr}
          \toprule
          Model           &GPP                   &N$_2$fix             & NPP                & Nitrification\\
          \midrule
          Base            &\(-0.047\pm 0.056\)   &\(-0.050\pm 0.020\)  &\(0.008\pm 0.024\)  &\(0.046\pm 0.045\)\\
          \hline
          BIN32           &\(0.018\pm 0.056\)    &\(-0.053\pm 0.021\)  &\(0.023\pm 0.017\)  &\(0.049\pm 0.045\)\\
          BIN256          &\(-0.044\pm 0.053\)   &\(-0.053\pm 0.021\)  &\(0.012\pm 0.023\)  &\(0.049\pm 0.044\)\\
          BIN512          &\(0.042\pm 0.008\)    &\(-0.052\pm 0.021\)  &\(0.010\pm 0.024\)  &\(0.047\pm 0.045\)\\
          BIN2048         &\(-0.032\pm 0.043\)   &\(-0.054\pm 0.022\)  &\(0.007\pm 0.025\)  &\(0.048\pm 0.044\)\\
          \hline
          L4              &\(-0.055\pm 0.022\)   &\(-0.014\pm 0.044\)  &\(0.007\pm 0.025\)  &\(0.050\pm 0.045\)\\
          L8              &\(0.158\pm 0.123\)    &\(0.031\pm 0.010\)   &\(0.006\pm 0.014\)  &\(0.049\pm 0.044\)\\
          L32             &\(-0.051\pm 0.050\)   &\(0.014\pm 0.020\)   &\(0.009\pm 0.024\)  &\(0.046\pm 0.045\)\\
          \hline
          D32             &\(-0.051\pm 0.020\)   &\(-0.593\pm 0.074\)  &\(0.008\pm 0.023\)  &\(0.048\pm 0.045\)\\
          D128            &\(-0.057\pm 0.023\)   &\(0.064\pm 0.012\)   &\(0.006\pm 0.015\)  &\(0.048\pm 0.045\)\\
          \hline
          S5              &\(-0.052\pm 0.020\)   &\(-0.125\pm 0.042\)  &\(0.008\pm 0.024\)  &\(0.046\pm 0.045\)\\
          S7              &\(-0.052\pm 0.021\)   &\(0.055\pm 0.031\)   &\(0.005\pm 0.015\)  &\(0.044\pm 0.046\)\\
          \hline
          T2              &\(-0.062\pm 0.042\)   &\(-0.053\pm 0.021\)  &\(0.014\pm 0.022\)  &\(0.048\pm 0.045\)\\
          T5              &\(0.179\pm 0.037\)    &\(0.229\pm 0.033\)   &\(-0.047\pm 0.007\) &\(0.113\pm 0.034\)\\
          \hline
          PD$\_$few       &\(0.073\pm 0.037\)    &\(0.031\pm 0.047\)   &\(0.017\pm 0.023\)  &\(0.050\pm 0.044\)\\
          PD$\_$0.3       &\(-0.053\pm 0.021\)   &\(0.020\pm 0.006\)   &\(0.011\pm 0.023\)  &\(0.047\pm 0.045\)\\
          PD$\_$Reg       &\(-0.053\pm 0.021\)   &\(-0.598\pm 0.078\)  &\(0.019\pm 0.023\)  &\(0.050\pm 0.045\)\\
          \hline
          NO$\_$Pre       &\(-0.555\pm 0.152\)  &\(-0.183\pm 0.086\)   &\(0.004\pm 0.018\)  &\(0.092\pm 0.013\)\\
          NO$\_$Bin       &\(-0.578\pm 0.015\)  &\(-0.590\pm 0.006\)   &\(-0.003\pm 0.012\) &\(0.054\pm 0.002\)\\
          \hline
          LR              &\(-0.755\pm 11.30\)  &\(-0.292\pm 0.470\)   &\(-0.023\pm 0.055\) &\(-0.305\pm 0.153\) \\
          RF              &\(-0.083\pm 0.151\)  &\(-0.063\pm 0.074\)   &\(0.313\pm 0.041\)  &\(-0.058\pm 0.119\) \\
          XGB             &\(-0.183\pm 0.178\)  &\(-0.004\pm 0.104\)   &\(0.264\pm 0.064\)  &\(-0.088\pm 0.182\) \\
          MLP             &\(-0.431\pm 0.357\)  &\(-0.063\pm 0.487\)   &\(-0.609\pm 1.123\) &\(-0.179\pm 0.072\)  \\
          TabPFN          &\(-0.108\pm 0.134\)  &\(-0.267\pm 0.093\)   &\(0.376\pm 0.049\)  &\(0.021\pm 0.078\) \\
          \bottomrule
        \end{tabular}
      \end{sc}
    \end{small}
  \end{center}
\end{table}

\section{Predictions of $p$CO$_2$, O$_2$, air-sea O$_2$ flux, and CR by OcMAE}
\label{appendix-pred-ocmae-other-variables}
\begin{figure}[h!]
  \centering
    \includegraphics[width=0.95\textwidth]{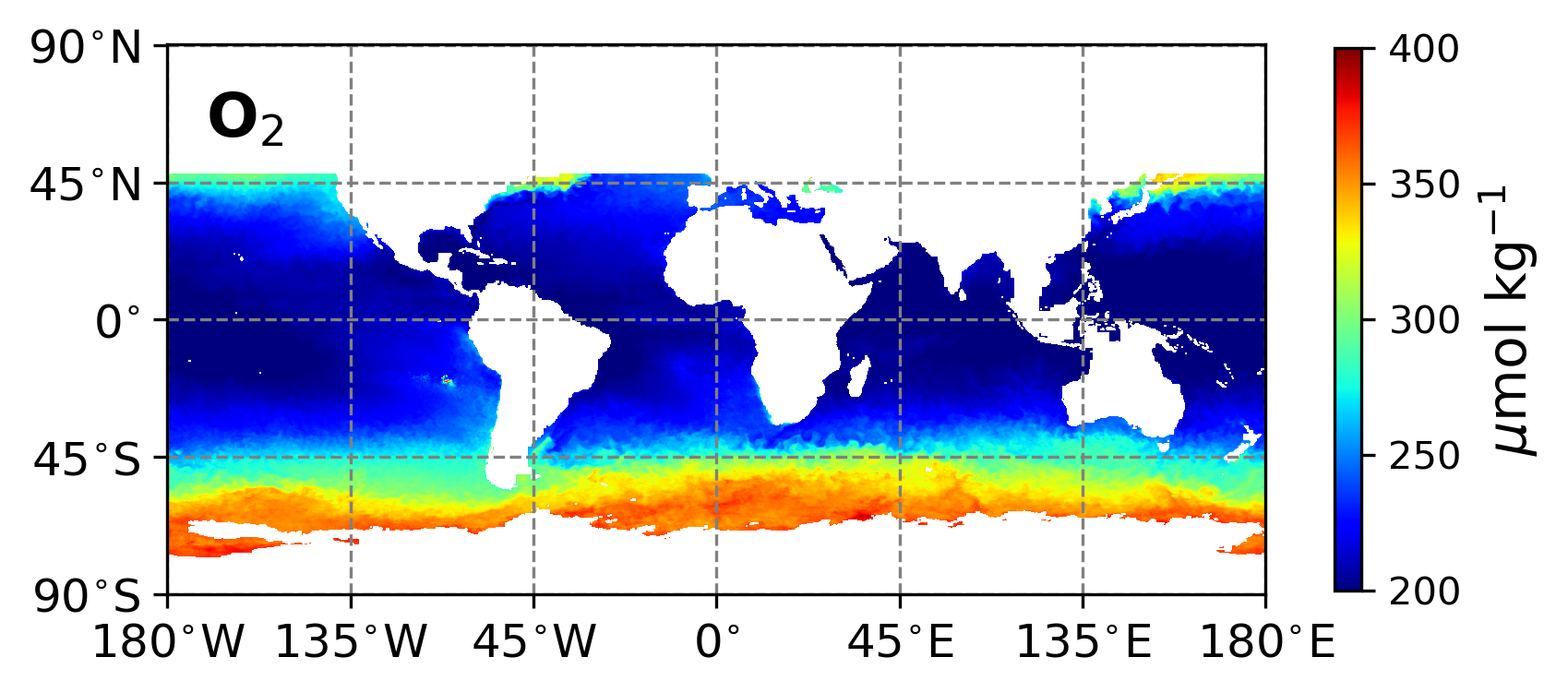}
    \caption{Global distribution of the first 8-day O$_2$ in 2022 estimated by OcMAE.}
  \label{figure_global_o2}
\end{figure}

\begin{figure}[h!]
  \centering
    \includegraphics[width=0.95\textwidth]{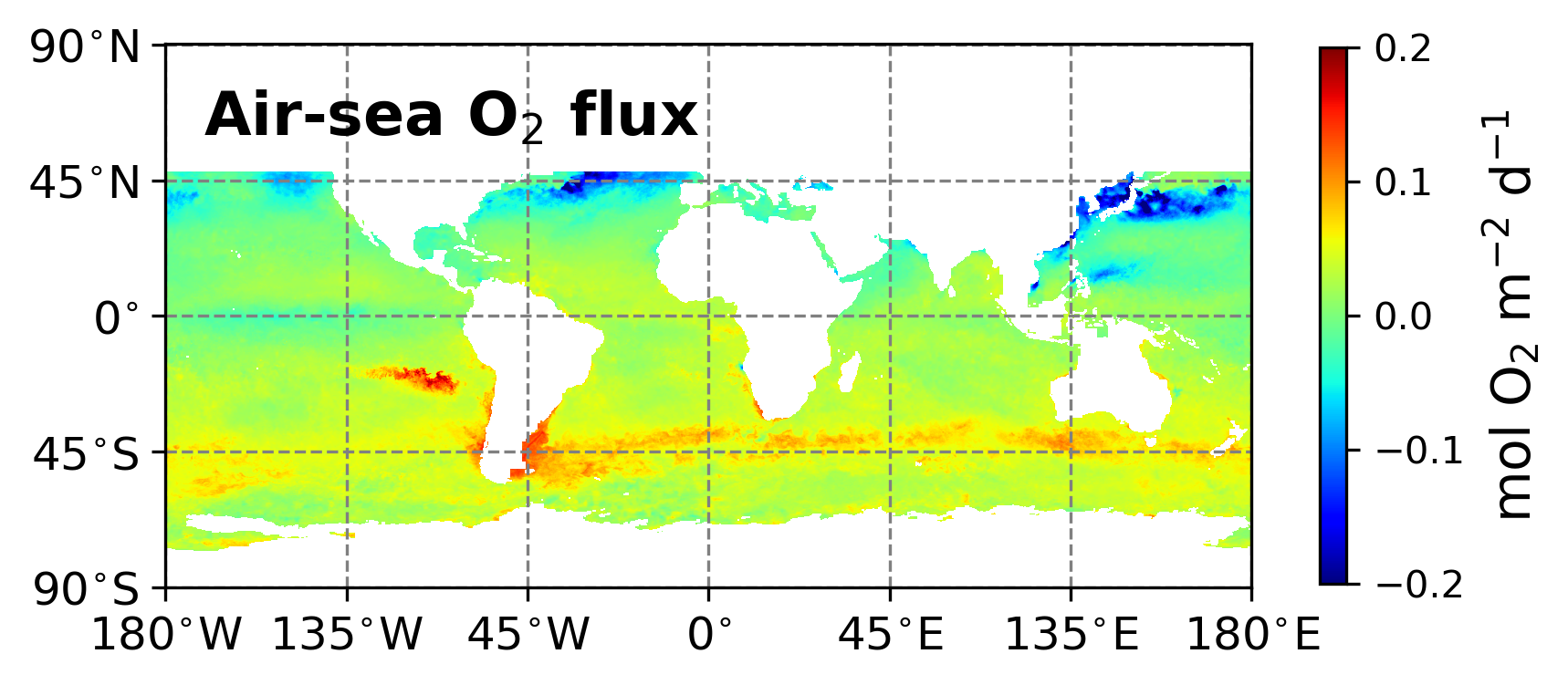}
    \caption{Global distribution of the first 8-day air-sea O$_2$ flux in 2022 estimated by OcMAE.}
  \label{figure_global_o2_flux}
\end{figure}

\begin{figure}[h!]
  \centering
    \includegraphics[width=0.95\textwidth]{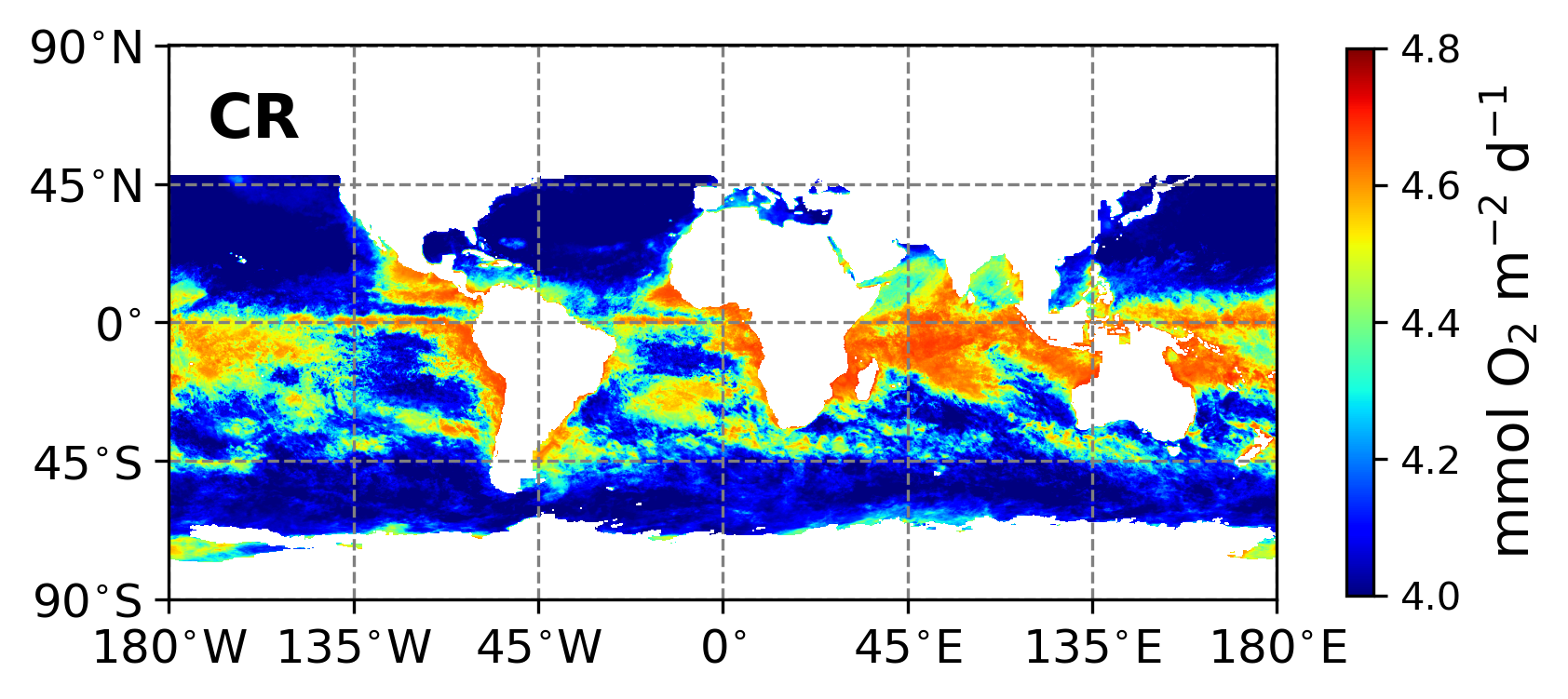}
    \caption{Global distribution of the first 8-day community respiration (CR) on the logarithmic space in 2022 estimated by OcMAE.}
  \label{figure_global_cr}
\end{figure}

The predicted distributions of global O$_2$, air-sea O$_2$ flux, and CR estimates are shown in Figures~\ref{figure_global_o2}-\ref{figure_global_cr}).


\section{Predictions of Benchmark Models}
\label{appendix-pred-benchmark}
\begin{figure}[h!]
  \centering
    \includegraphics[width=0.95\textwidth]{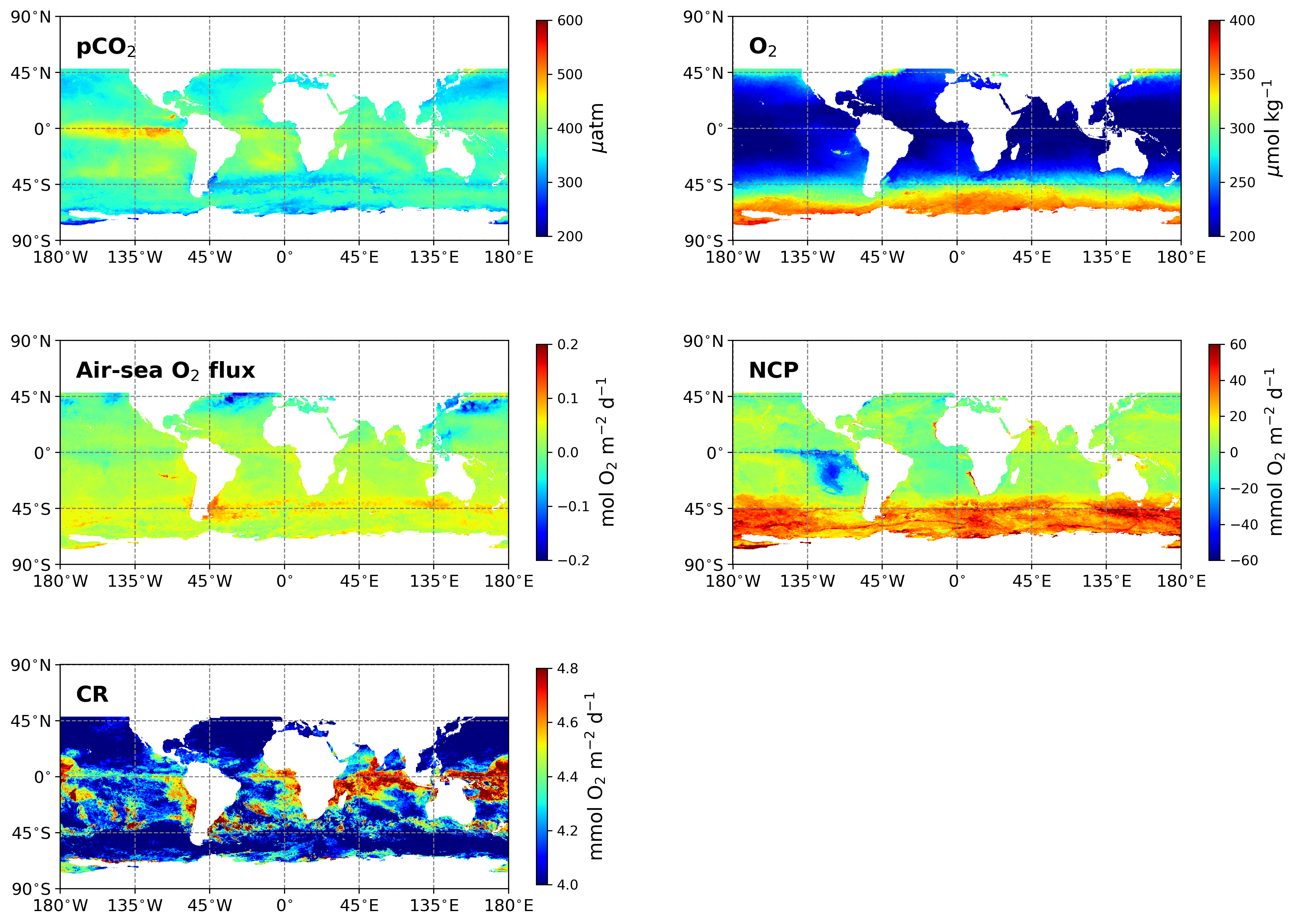}
    \caption{Global distributions of the first 8-day \(p\)CO$_{2}$, dissolved oxygen (O$_{2}$), air-sea oxygen flux, net community production (NCP), and community respiration (CR) on the logarithmic space in 2022 estimated by extreme gradient boosting.}
  \label{figure_global_estimate_xgb}
\end{figure}

\begin{figure}[h!]
  \centering
    \includegraphics[width=0.95\textwidth]{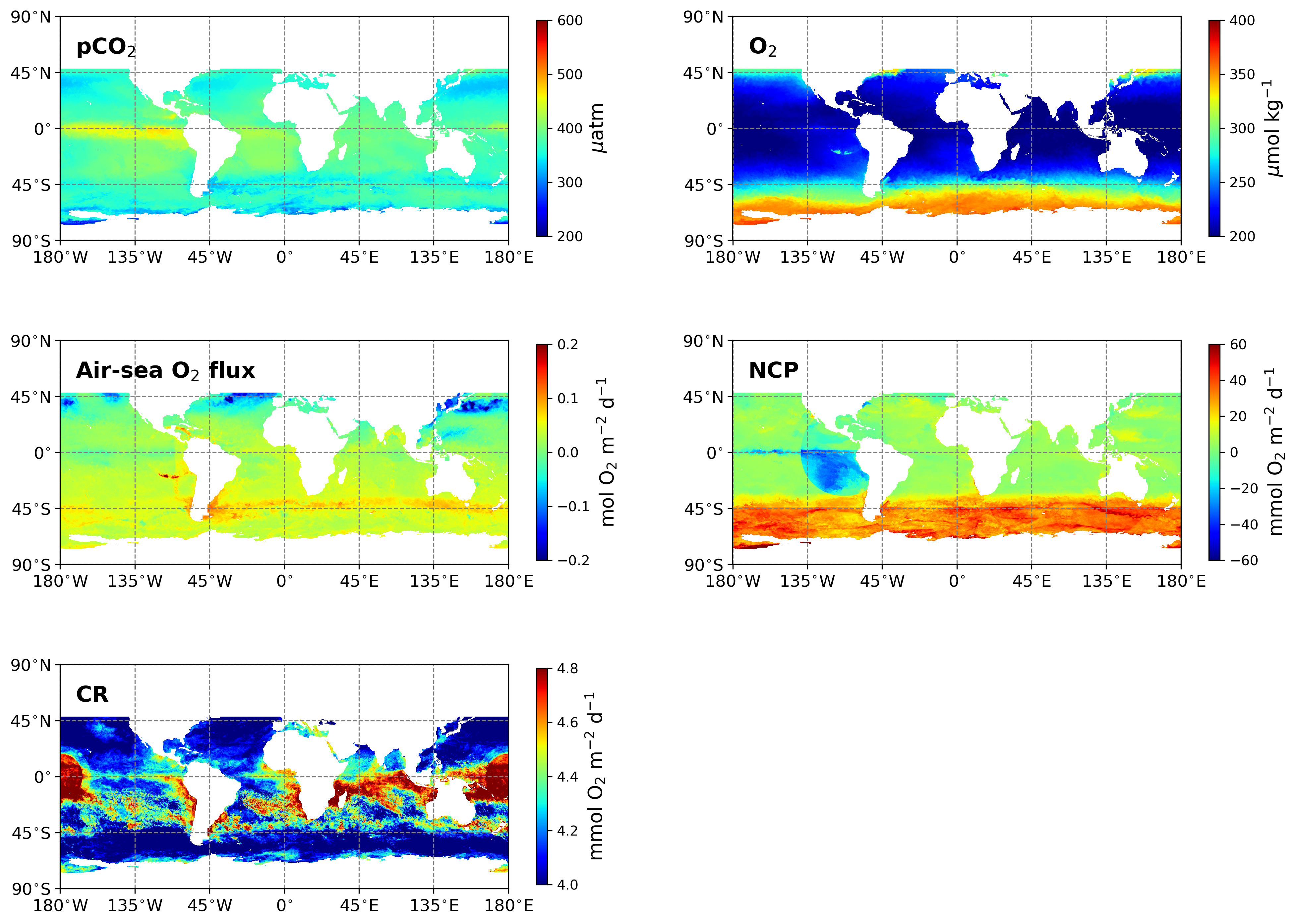}
    \caption{Global distributions of the first 8-day \(p\)CO$_{2}$, dissolved oxygen (O$_{2}$), air-sea oxygen flux, net community production (NCP), and community respiration (CR) on the logarithmic space in 2022 estimated by random forests. The notable artifacts in NCP estimates in the eastern equatorial Pacific arise from input variable latitude and longitude, which are given high weights by the model.}
  \label{figure_global_estimate_rf}
\end{figure}

\begin{figure}[h!]
  \centering
    \includegraphics[width=0.95\textwidth]{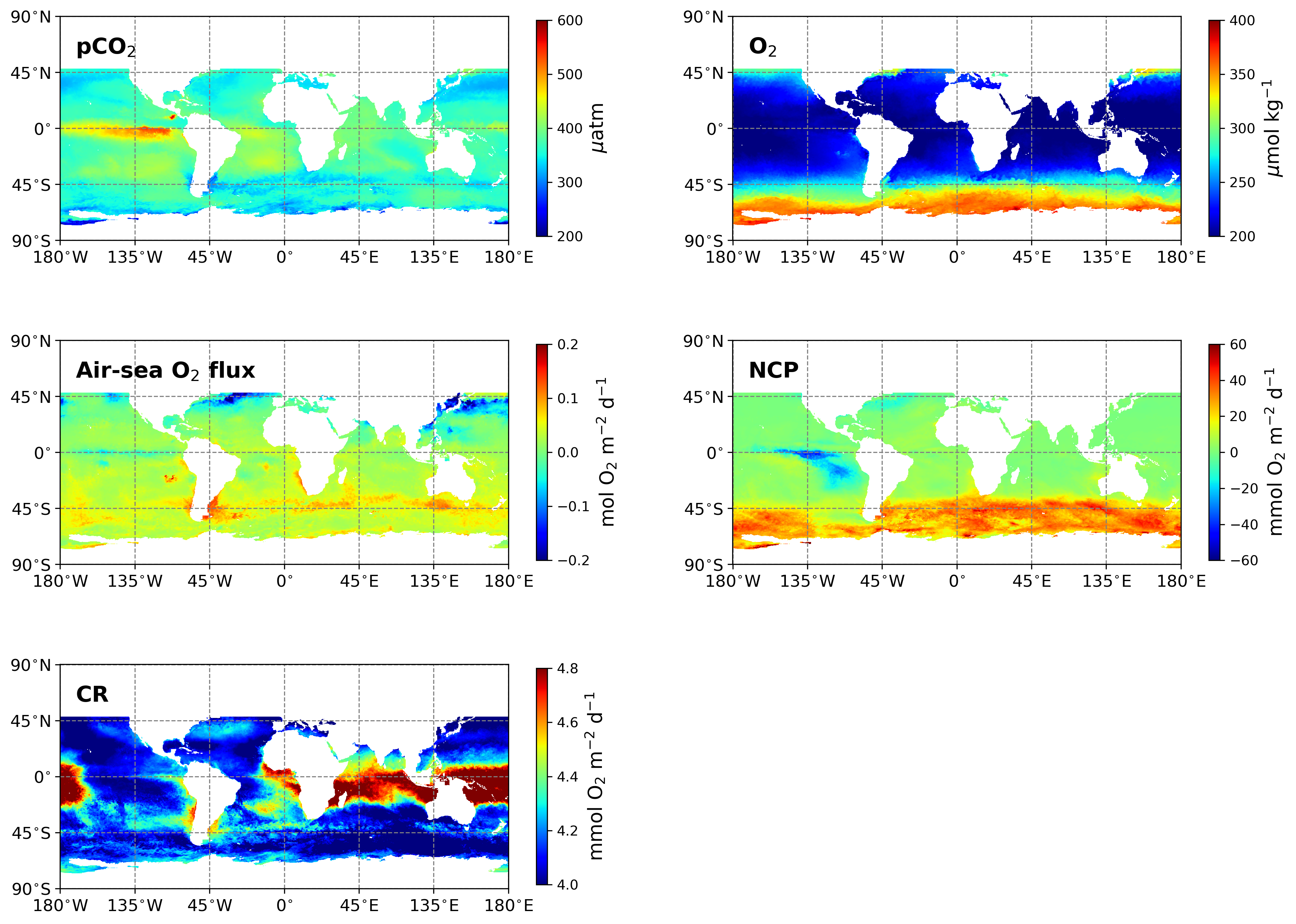}
    \caption{Global distributions of the first 8-day \(p\)CO$_{2}$, dissolved oxygen (O$_{2}$), air-sea oxygen flux, net community production (NCP), and community respiration (CR) on the logarithmic space in 2022 estimated by tabular prior-data fitted networks.}
  \label{figure_global_estimate_tabpfn}
\end{figure}

Global distributions of the first 8-day \(p\)CO$_{2}$, surface-ocean O$_{2}$, air-sea O$_2$ flux, NCP, and CR in 2022 by XGB, RF, and TabPFN are shown in Figures~\ref{figure_global_estimate_xgb}-\ref{figure_global_estimate_tabpfn}.

\end{document}